\documentclass[dvipsnames]{article}

\usepackage{colm2024_conference}

\usepackage[T1]{fontenc}
\usepackage[utf8]{inputenc}

\usepackage{amsmath,amsfonts,bm}

\def\eqref#1{equation~\ref{#1}}

\def\1{\bm{1}}

\DeclareMathAlphabet{\mathsfit}{\encodingdefault}{\sfdefault}{m}{sl}
\SetMathAlphabet{\mathsfit}{bold}{\encodingdefault}{\sfdefault}{bx}{n}

\usepackage{booktabs}
\usepackage{graphicx}
\usepackage{enumitem}
\usepackage{float}
\usepackage{placeins}
\usepackage{caption}
\usepackage{subcaption}
\usepackage{multirow}
\usepackage{multicol}
\usepackage{tabularx}
\usepackage{makecell}
\usepackage[skins,breakable]{tcolorbox}
\usepackage{adjustbox}
\usepackage{xurl}
\usepackage{pifont}
\usepackage{array}

\providecommand{\checkmark}{}
\renewcommand{\checkmark}{\ding{51}}

\definecolor{qianfan_blue}{HTML}{0068B7}
\definecolor{qianfan_lightblue}{HTML}{00A0E9}
\definecolor{qianfan_gray}{HTML}{7F7F7F}

\newcommand{\bench}{MiaodaBench}

\renewcommand{\codelink}{https://github.com/baidubce/Miaoda-Bench}
\renewcommand{\datalink}{https://huggingface.co/datasets/baidu/miaoda_bench}

\title{\bench: Benchmarking End-to-End Application Construction}

\author{%
\mbox{\textbf{Daxiang Dong}\textsuperscript{1}},\enspace
\mbox{\textbf{Haoran Wang}\textsuperscript{1}},\enspace
\mbox{\textbf{Chunhua Luo}\textsuperscript{1}},\enspace
\mbox{\textbf{Haifeng Zhang}\textsuperscript{1}},\enspace
\mbox{\textbf{Yuxuan Li}\textsuperscript{1}},\\[3pt]
\mbox{\textbf{Hengshan Liu}\textsuperscript{2}},\enspace
\mbox{\textbf{Xiao Su}\textsuperscript{1}},\enspace
\mbox{\textbf{Wenyu Zhang}\textsuperscript{1}},\enspace
\mbox{\textbf{Lun Tian}\textsuperscript{1}},\enspace
\mbox{\textbf{Mingyang Dai}\textsuperscript{1}},\enspace
\mbox{\textbf{Longwei Li}\textsuperscript{1}},\\[3pt]
\mbox{\textbf{Cheng Ju}\textsuperscript{1}},\enspace
\mbox{\textbf{Wei Tang}\textsuperscript{1}},\enspace
\mbox{\textbf{Guqi Peng}\textsuperscript{1}},\enspace
\mbox{\textbf{Guangxiang Zhu}\textsuperscript{1}},\enspace
\mbox{\textbf{Jianmin Wu}\textsuperscript{1}}\\[6pt]
{\normalfont\normalsize
\textsuperscript{1}Baidu Inc.\qquad
\textsuperscript{2}Beijing Institute of Technology}
}

\begin{document}
\emergencystretch=1.5em

\maketitle

\begin{abstract}
\emergencystretch=1em
Coding agents are increasingly deployed as products that build \emph{complete applications} from natural-language requirements, yet existing benchmarks evaluate function-level correctness, repository-level issue fixing, or single-page web generation judged by holistic human preference. None measures the end-to-end ability to deliver a full, runnable, and \emph{well-designed} application across the forms industrial users actually request. We present \bench{}, a benchmark abstracted, under a strict desensitization and deduplication pipeline, from the production traffic of Miaoda, a commercial no-code application-generation platform, covering five categories: web apps, tools, games, mini programs, and mobile apps. \bench{} provides (i) $184$ tasks derived from anonymized real user requirements, each shipping both the original user query and a structured Product Requirements Document (PRD) with an operational acceptance rubric and a difficulty label (D1--D4); (ii) a reproducible construction-and-execution harness reimplementing the Code Arena specification with sealed, restorable artifacts; and (iii) an interactive dual-axis reward agent scoring each delivered application on two orthogonal axes---\emph{usability}, verified by actively operating the deployed app in a browser runtime, and \emph{aesthetics}, a versioned nine-dimension ($47$-item) rubric distilled from production design reviews. To our knowledge, \bench{} is the first coding-agent benchmark to jointly evaluate usability and aesthetics under structured, reproducible criteria without collapsing them into a single composite preference. Across nine frontier models, four quality metrics crown three different leaders---Qwen3.8-Max on the excellent rate ($60.9\%$), Kimi K3 on the usable rate ($91.3\%$), and Qwen3.8-Flash on the aesthetic mean and pass rate ($84.90$, $39.7\%$). Difficulty rather than application category decides the leaderboard: both axes degrade sharply at the D3$\rightarrow$D4 cliff, where the cross-model usability spread widens from $8.5$ to $45.5$ percentage points, and $55.6\%$ of between-model aesthetic discrimination comes from a single positive dimension measuring deliberate visual highlights rather than defect avoidance. We release the task suite, construction harness, reward agent, and evaluation artifacts to support research on application-building agents and reward modeling.
\end{abstract}

\section{Introduction}
\label{sec:intro}

Coding agents are moving from completing code to delivering products. Where early systems were judged on autocomplete and single-function synthesis, current agents are deployed as end-to-end application builders: a user states a requirement in natural language---often a single paragraph, occasionally with reference assets---and the agent is expected to return a \emph{running application}, not a diff or an isolated code snippet. Commercial no-code and application-generation platforms have made this the primary consumption mode of code models~\citep{fromprompttoproduct2025}, and the unit of delivery has shifted accordingly: an application must build, launch, respond accurately to a user's intended workflow, and look presentable enough that a user would accept and share it, all from a single specification without interactive debugging by the requester. Evaluating such a system by any isolated slice of that chain---the static source code it emits, the initial landing page it renders, or the impression a rater forms in a few seconds---answers a different question than whether a working, well-crafted product was delivered.

\begin{figure*}[t]
    \centering
    \includegraphics[width=\textwidth]{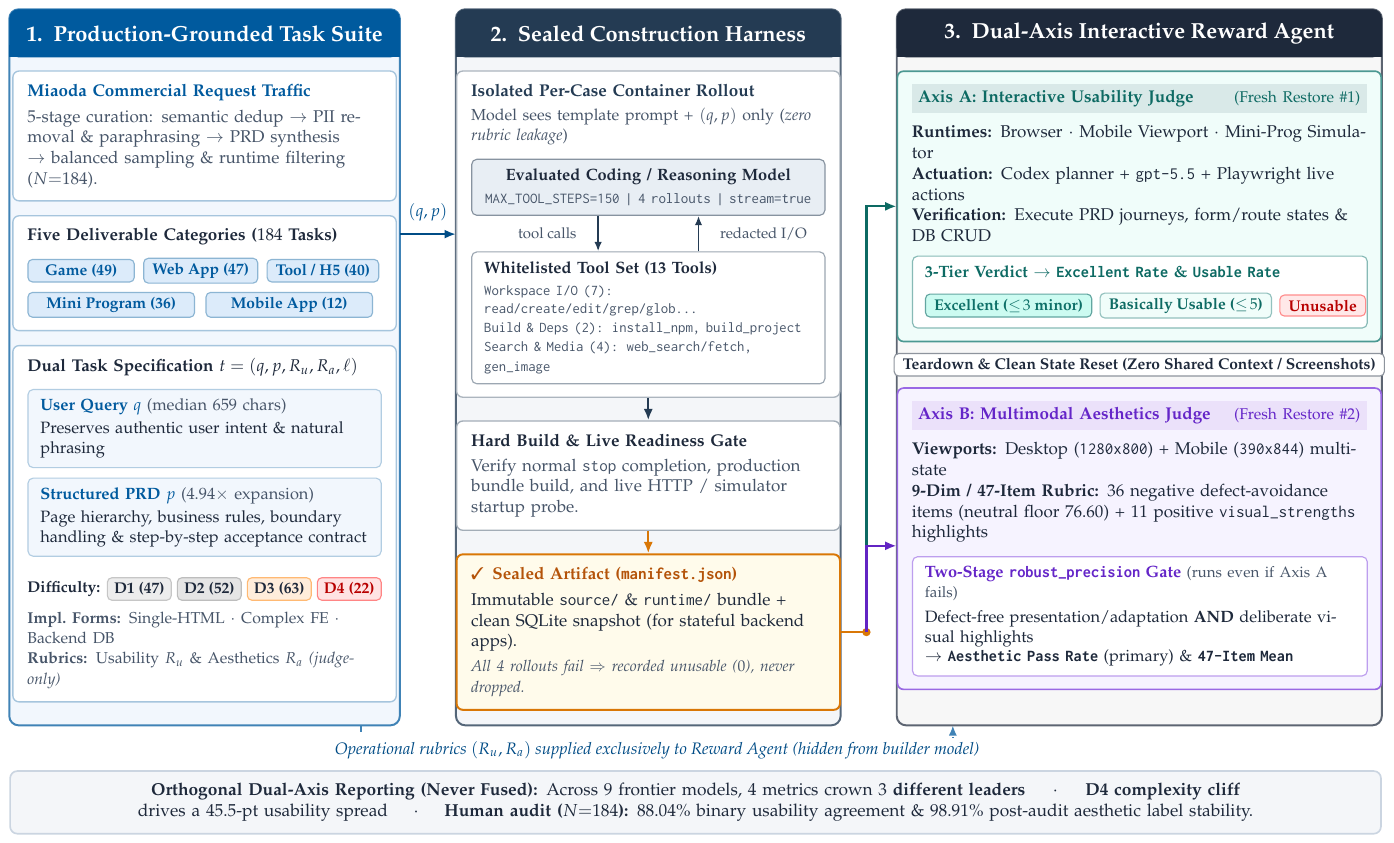}
    \caption{Overview of \bench{}. Tasks abstracted from production requirements are built inside an isolated, tool-whitelisted construction harness into sealed application artifacts, then restored into fresh per-category runtimes for independent usability and aesthetics evaluation.}
    \label{fig:overview}
\end{figure*}

Existing code-generation evaluations fall into three levels, none of which answers this product-delivery question:
\begin{itemize}[leftmargin=1.8em, itemsep=2pt, topsep=3pt]
    \item \emph{Function- and snippet-level benchmarks} such as HumanEval~\citep{chen2021humaneval}, MBPP~\citep{austin2021mbpp}, LiveCodeBench~\citep{jain2024livecodebench}, and BigCodeBench~\citep{zhuo2024bigcodebench} measure algorithmic correctness of isolated routines against unit tests.
    \item \emph{Repository-level benchmarks} such as SWE-bench and its multimodal extension~\citep{jimenez2024swebench,yang2024swebenchmm}, along with terminal-oriented suites~\citep{terminalbench2025}, start from a mature codebase and evaluate issue localization and patch repair rather than from-scratch application construction.
    \item \emph{Arena-level evaluations} such as Code Arena~\citep{codearena2024} and WebDev Arena~\citep{webdevarena2025} rely on pairwise human preference over mostly single-page web apps, without structured per-task acceptance criteria and without coverage of mini programs or mobile apps.
\end{itemize}
Recent application-generation benchmarks close part of this gap, yet each commits to a narrow slice: Vision2Web~\citep{vision2web2026} and WebCoderBench~\citep{webcoderbench2026} stay within web deliverables, MiniAppBench~\citep{miniappbench2026} within assistant-returned interactive HTML, and Cookie-Bench~\citep{cookiebench2026} and Tencent WorkBuddy Bench~\citep{workbuddy2026} add verification stages without spanning the full spectrum of application forms industrial users request (Section~\ref{sec:related}).

A delivered application is accepted on two conditions applied separately by users: it must \emph{work}---the stated goal can be completed through normal interaction---and it must \emph{look right}---the visual presentation is coherent, intentional, and presentable. Existing evaluations capture at most one, and usually indirectly. Functional benchmarks report pass rates over checkable behavior while ignoring visual presentation; design-quality instruments such as VisAWI~\citep{moshagen2010visawi} and learned scorers like UIClip~\citep{wu2024uiclip} measure visual quality on static UI artifacts rather than inside an end-to-end build-and-run pipeline; and arena-style leaderboards~\citep{codearena2024,webdevarena2025,designarena2025} compress presentation, functionality, and content into one holistic preference vote, ranking systems without diagnosing what failed. In practice, a model can lead functional delivery while placing near the bottom on visual design---or vice versa---and existing benchmarks lack the structure to separate these regimes. To our knowledge, \bench{} is the first coding-agent benchmark to treat usability and aesthetics as two \emph{independently judged, rubric-based} axes over the same deployed artifact, evaluated jointly but never fused into a single aggregate score.

We construct \bench{} from the request traffic of Miaoda, a production no-code application-generation platform. This provenance grounds the suite in a realistic requirement distribution, production-validated acceptance criteria, and a real build-and-serve pipeline abstracted into a reproducible harness rather than a toy sandbox (Figure~\ref{fig:overview}). Each of the $184$ tasks preserves both the desensitized user query and its structured PRD, carries a difficulty tier (D1--D4) and an implementation-form tag, and spans five application categories; delivered applications are scored by a dual-axis reward agent along independent usability and aesthetics policies (Section~\ref{sec:reward}).

Evaluating nine frontier reasoning and coding models under one fixed reference scaffold yields three headline findings:
\begin{enumerate}[leftmargin=1.8em, itemsep=2pt, topsep=3pt]
    \item \textbf{No single metric identifies the best system.} Kimi K3 leads the usable rate ($91.3\%$), Qwen3.8-Max leads the excellent rate ($60.9\%$), and Qwen3.8-Flash leads both the aesthetic checklist mean and binary pass rate ($84.90$, $39.7\%$). Excellence and usability diverge in both directions because they measure different tails---full-standard completion versus outright failure avoidance---while aesthetics dissociates even more sharply: HY4-Preview ranks second on usability ($90.8\%$) yet near the bottom on aesthetic pass ($14.7\%$), and Claude Opus 4.8 posts the third-highest excellent rate ($48.9\%$) alongside the field's lowest aesthetic pass rate ($13.0\%$).
    \item \textbf{Difficulty, not application category, sets the functional ceiling.} Pooled usability is near-saturated on D1 ($91.3\%$) and D2 ($91.9\%$), erodes at D3 ($79.0\%$), and drops sharply at D4 ($61.1\%$), where the cross-model spread widens from $8.5$ to $45.5$ percentage points. Across the five application categories, by contrast, pooled usability varies by only $3.4$ points ($82.1\%$--$85.5\%$), showing that leaderboard separation is governed primarily by structural and logical complexity at the hard tail.
    \item \textbf{Aesthetics discriminates as a binary gate, not as a checklist mean.} Across all nine models, the $47$-item aesthetic mean spans only $75.82$--$84.90$ (near the defect-free neutral reference of $76.60$), whereas the binary pass rate spans $13.0\%$--$39.7\%$---a three-fold spread---with $55.6\%$ of weighted discrimination coming from the single positive dimension (\texttt{visual\_strengths}). Current frontier models reliably avoid elementary layout and typography defects, but most fail to exercise deliberate visual intent.
\end{enumerate}

Our contributions are fourfold:
\begin{itemize}[leftmargin=1.8em, itemsep=2pt, topsep=3pt]
    \item \textbf{A five-category production-grounded task suite with dual specification.} $184$ tasks spanning web app, tool, game, mini program, and mobile app, abstracted and desensitized from production requests, each pairing the user query with a feature-checkable PRD and stratified by category, difficulty (D1--D4), and implementation form (Section~\ref{sec:benchmark}).
    \item \textbf{A reproducible construction-and-execution harness.} A containerized build-run-interact environment reimplementing the Code Arena specification with per-category runtimes and sealed, side-effect-free restores so every score is attributable to the model rather than bespoke agent scaffolding (Section~\ref{sec:harness}).
    \item \textbf{An empirically audited dual-axis reward agent.} An interactive evaluator operating deployed applications to judge usability and aesthetics as independent policies. In a full-suite human assessment on $184$ Kimi K3 applications, binary usability judgments reach $88.04\%$ human--machine agreement ($162/184$), and aesthetic binary verdicts exhibit $98.91\%$ label stability ($182/184$) under human checklist error auditing, defining clear operational bounds for large-scale automated screening paired with targeted human review (Section~\ref{sec:reward}).
    \item \textbf{Comprehensive cross-model benchmarking and failure attribution.} An evaluation of nine open-weight and proprietary frontier models demonstrating metric divergence across axes, hard-tail separation at D4, and concrete failure modes such as thematically generic templates and delivery truncation (Sections~\ref{sec:experiments}--\ref{sec:analysis}).
\end{itemize}

\section{Related Work}
\label{sec:related}

\textbf{Function-Level and Repository-Level Code Generation.}
Early coding benchmarks evaluate isolated algorithmic synthesis---HumanEval~\citep{chen2021humaneval}, MBPP~\citep{austin2021mbpp}, LiveCodeBench~\citep{jain2024livecodebench}, and BigCodeBench~\citep{zhuo2024bigcodebench}---and increasingly saturate as frontier models advance. Repository-level suites such as SWE-bench~\citep{jimenez2024swebench}, SWE-bench Multimodal~\citep{yang2024swebenchmm}, and Terminal-Bench~\citep{terminalbench2025} evaluate issue resolution and command execution within pre-existing repositories. Both families test conformance against a supplied code specification---a function signature or an established codebase---rather than end-to-end product construction from a blank user requirement, and neither evaluates whether a delivered interface is visually presentable.

\textbf{Web/UI Generation and Arena-Style Evaluation.}
A rapidly expanding literature evaluates web and application generation along three lines, summarized in Table~\ref{tab:positioning}. \emph{Design-to-code} benchmarks such as Design2Code~\citep{si2024design2code} and DesignBench~\citep{designbench2025} measure visual similarity against a target reference screenshot, testing visual replication rather than open-ended product design. \emph{Open-ended construction} benchmarks vary in deliverable scope and verification depth: Vision2Web~\citep{vision2web2026} and WebCoderBench~\citep{webcoderbench2026} evaluate web deliverables via agentic verification or multi-metric suites; MiniAppBench~\citep{miniappbench2026} targets interactive HTML responses in assistant interfaces; FullStack-Agent~\citep{fullstackbench2026} and PlayCoder~\citep{playcoder2026} probe full-stack web testing and playable GUI games; and recent benchmarks including VISTA~\citep{vista2026}, WebGen-Bench~\citep{webgenbench2025}, WebGen-V Bench~\citep{webgenv2026}, Web-Bench~\citep{webbench2025}, FrontendBench~\citep{frontendbench2025}, ProductWebGen~\citep{productwebgen2026}, InteractWeb-Bench~\citep{interactwebbench2026}, ArtifactsBench~\citep{artifactsbench2025}, WebCompass~\citep{webcompass2026}, Cookie-Bench~\citep{cookiebench2026}, and Tencent WorkBuddy Bench~\citep{workbuddy2026} introduce specialized verification stages over specific slices of web or workspace tasks. \emph{Arena-style} platforms---Code Arena~\citep{codearena2024}, WebDev Arena~\citep{webdevarena2025}, Design Arena~\citep{designarena2025}, UI-Bench~\citep{uibench2025}, App-Bench~\citep{appbench2025}, and human-centered platform studies~\citep{fromprompttoproduct2025}---collect holistic human preference votes without per-task diagnostic rubrics, compressing functional correctness, content, and visual appeal into a single win rate. Across all three lines, visual presentation is either unmeasured or entangled with functionality; no prior benchmark reports aesthetics as a separately judged, rubric-grounded pass rate over the same deployed application across five distinct deliverable forms.

\begin{table}[t]
\centering
\small
\renewcommand{\arraystretch}{1.1}
\begin{tabular*}{\textwidth}{@{\extracolsep{\fill}}lccccc@{}}
\toprule
\textbf{Benchmark} & \textbf{App Forms} & \textbf{Live Run} & \textbf{Struct.\ Rubric} & \textbf{Visual Quality} & \textbf{Separate Axis} \\
\midrule
SWE-bench~\citep{jimenez2024swebench}              & 1 & \checkmark & \checkmark & --         & -- \\
Design2Code~\citep{si2024design2code}              & 1 & --         & --         & similarity & -- \\
WebGen-Bench~\citep{webgenbench2025}               & 1 & \checkmark & \checkmark & --         & -- \\
Vision2Web~\citep{vision2web2026}                  & 1 & \checkmark & \checkmark & partial    & -- \\
WebCoderBench~\citep{webcoderbench2026}            & 1 & \checkmark & \checkmark & partial    & -- \\
MiniAppBench~\citep{miniappbench2026}              & 1 & \checkmark & \checkmark & --         & -- \\
Cookie-Bench~\citep{cookiebench2026}               & 1 & \checkmark & \checkmark & \checkmark & -- \\
ArtifactsBench~\citep{artifactsbench2025}          & 1 & \checkmark & --         & \checkmark & -- \\
Code Arena~\citep{codearena2024}                   & 1 & \checkmark & --         & preference & -- \\
WebDev Arena~\citep{webdevarena2025}               & 1 & \checkmark & --         & preference & -- \\
UI Quality Bench~\citep{uiqualitybench2026}        & -- & --        & \checkmark & \checkmark & n/a \\
UIClip~\citep{wu2024uiclip}                        & -- & --        & --         & \checkmark & n/a \\
\midrule
\textbf{\bench{} (Ours)}                           & \textbf{5} & \checkmark & \checkmark & \checkmark & \checkmark \\
\bottomrule
\end{tabular*}
\caption{Positioning of \bench{} against representative code, web-generation, arena, and UI-quality benchmarks. ``App Forms'' counts distinct application categories covered; ``Live Run'' indicates that the generated artifact is built, served, and actively exercised; ``Struct.\ Rubric'' indicates checkable per-task acceptance criteria; and the final two columns distinguish whether visual design quality is evaluated and whether it is reported as an orthogonal axis rather than folded into a composite score or preference vote.}
\label{tab:positioning}
\end{table}

\textbf{LLM/Agent-as-Judge and Aesthetic Quality Instruments.}
Research on LLM-as-a-judge reliability~\citep{zheng2023judging} and critiques of automated judges for web development quality~\citep{webdevjudge2026} underscore the gap between static or rubric-free LLM scoring and human verification. Our reward agent addresses this by actively interacting with the live deployed application via Playwright while separating functional verification from multimodal visual inspection. Our aesthetic construct builds upon psychometrically validated human-factors scales---VisAWI~\citep{moshagen2010visawi,moshagen2013visawis}, UEQ~\citep{laugwitz2008ueq}, SUS~\citep{brooke1996sus}, and WCAG~2.2~\citep{wcag22}---as well as data-driven interface scorers such as UIClip~\citep{wu2024uiclip}, designer-rated corpora like UI Quality Bench~\citep{uiqualitybench2026}, and agentic aesthetic feedback in OpenDesign~\citep{opendesign2026}, operationalizing production design-review standards into a versioned $47$-item checklist wired directly into an automated evaluation harness.

\section{The \bench{} Task Suite}
\label{sec:benchmark}

\subsection{Design Principles, Task Format, and Difficulty Stratification}
\label{sec:benchmark:principles}
\label{sec:benchmark:format}
\label{sec:benchmark:difficulty}

\bench{} is governed by four design principles:
\begin{enumerate}[leftmargin=1.8em, itemsep=2pt, topsep=3pt]
    \item \textbf{Authenticity:} Tasks are abstracted from real user traffic of a commercial no-code platform through desensitization and stratified sampling, preserving genuine requirement diversity and natural user phrasing.
    \item \textbf{Dual specification:} Every task ships both the original user query $q$, retaining raw user intent and concise phrasing, and a structured PRD $p$, reorganizing that intent into an implementation-oriented specification (application overview, target users and scenarios, page hierarchy and module features, business rules, boundary/exception handling, step-by-step acceptance criteria, and explicitly out-of-scope features). A bare query states a goal without pinning concrete feature points, forcing a judge to score surface plausibility and inflating ratings for hollow prototypes. Enumerating checkable features in the PRD holds every model to an explicit functional contract while enabling future studies on raw-query-to-PRD requirement engineering.
    \item \textbf{Difficulty stratification:} Tasks are stratified across four complexity tiers (D1--D4) to expose capability cliffs across easy, standard, and complex system designs.
    \item \textbf{Operational acceptance:} Every task ships structured evaluation rubrics consumed directly by the interactive reward agent (Section~\ref{sec:reward}).
\end{enumerate}

Formally, each task is a tuple $t = (q, p, R_u, R_a, \ell)$ consisting of the natural-language query $q$, the structured PRD $p$, a task-specific usability rubric $R_u$ derived from the PRD's acceptance criteria, the versioned aesthetics rubric $R_a$ (Section~\ref{sec:reward:aesthetics}), and a difficulty level $\ell \in \{\text{D1}, \text{D2}, \text{D3}, \text{D4}\}$. Tasks may additionally include multimodal reference materials or a \texttt{with-backend} persistence flag requiring a working server-side database.

Difficulty is assigned by a fixed-rubric LLM annotator scoring two complementary dimensions from the PRD: \emph{structural scale} ($S$), capturing the number and hierarchy of pages/modules and whether multiple independent role-facing ends exist; and \emph{logic depth} ($L$), capturing state transitions, cross-module data constraints, algorithmic mechanics, and real-time synchronization. A deterministic rule maps $(S, L)$ into D1 (compact structure, shallow logic), D2 (standard-scale application), D3 (high demands on logical rigor or multi-module organization), and D4 (both large structural scale and deep business or state logic).

\subsection{Comparison with Recent Application-Generation Benchmarks}
\label{sec:benchmark:comparison}

Table~\ref{tab:comparison-appgen} contrasts \bench{} against contemporary application-generation suites. First, on \emph{deliverable breadth}, prior benchmarks commit to a single artifact form---web pages (Vision2Web, WebCoderBench, Cookie-Bench), full-stack websites (FullStack-Agent), assistant HTML widgets (MiniAppBench), or desktop GUI games/apps (PlayCoder)---whereas \bench{} evaluates five distinct forms under one unified harness, allowing direct cross-category comparison within a single benchmark run. Second, on \emph{per-task grounding}, existing suites typically pair a bare prompt with crawled reference prototypes (Vision2Web, PlayCoder), author-written unit tests (FullStack-Agent, WorkBuddy), or generic heuristic metrics (WebCoderBench). By pairing real user queries with structured PRDs and production-derived rubrics, \bench{} prevents non-functional visual shells from scoring well while avoiding rigid pixel-matching against a single reference implementation. While WebCoderBench samples $1{,}572$ web prompts for broad web-only coverage, \bench{} trades raw prompt count ($184$ tasks) for five-form runtime support, D1--D4 complexity balance, bounded multi-attempt build recovery, and independent dual-axis interactive verification.

\begin{table}[t]
\centering
\small
\setlength{\tabcolsep}{6pt}
\renewcommand{\arraystretch}{1.15}
\begin{tabularx}{\textwidth}{@{}l r l l >{\raggedright\arraybackslash}X@{}}
\toprule
\textbf{Benchmark} & \textbf{Tasks} & \textbf{Form} & \textbf{Difficulty} & \textbf{Evaluation Mechanism} \\
\midrule
Vision2Web~\citep{vision2web2026}          & $193$     & Web           & 3 tiers & GUI agent verifier + VLM judge \\
WebCoderBench~\citep{webcoderbench2026}    & $1{,}572$ & Web           & None    & 24 rule- and LLM-based metrics \\
FullStack-Agent~\citep{fullstackbench2026} & --        & Full-stack    & None    & Frontend / backend / DB test cases \\
MiniAppBench~\citep{miniappbench2026}      & $500$     & HTML widget   & 3 tiers & Agentic browser interaction test \\
PlayCoder~\citep{playcoder2026}            & $43$      & GUI / games   & None    & LLM playthrough agent \\
Cookie-Bench~\citep{cookiebench2026}       & $1{,}000$ & Web           & 3 tiers & Three-stage interaction agent \\
WorkBuddy Bench~\citep{workbuddy2026}      & $260$     & 4 domains     & None    & Unit tests / rubrics / rule checks \\
\midrule
\textbf{\bench{} (Ours)}                   & $184$     & \textbf{5 forms} & \textbf{D1--D4} & \textbf{Interactive dual-axis reward agent} \\
\bottomrule
\end{tabularx}
\caption{Comparison with recent end-to-end application-generation benchmarks. ``Form'' records deliverable types; ``Difficulty'' indicates explicit task-complexity stratification. All listed suites build and serve executable artifacts.}
\label{tab:comparison-appgen}
\end{table}

\subsection{Five Application Categories and Suite Composition}
\label{sec:benchmark:categories}

\bench{} spans five categories organized across three functional regimes---browser-delivered software, mobile-oriented runtimes, and interaction-intensive games:
\begin{itemize}[leftmargin=1.8em, itemsep=2pt, topsep=3pt]
    \item \textbf{Web App ($47$ tasks, $25.5\%$):} Multi-page or rich browser applications including corporate/product portals, content communities, analytics dashboards, and role-based management systems.
    \item \textbf{Tool ($40$ tasks, $21.7\%$):} Utility-centric applications focused on data transformation, calculation, analysis, content generation, or interactive technical demonstrations, including five lightweight mobile-WebView (H5) single-task workflows.
    \item \textbf{Game ($49$ tasks, $26.6\%$):} Applications centered on explicit gameplay mechanics---real-time input, animation loops, collision/state progression, scoring, levels, and win/lose termination---isolated as a dedicated category so demanding state-loop synthesis is not averaged away.
    \item \textbf{Mini Program ($36$ tasks, $19.6\%$):} Applications targeting mini-program ecosystems (primarily WeChat Mini Programs), constrained by platform-specific navigation bars, tab layouts, lifecycle hooks, and package conventions.
    \item \textbf{Mobile App ($12$ tasks, $6.5\%$):} Smartphone-first applications requiring touch-oriented interaction layouts and mobile viewport ergonomics.
\end{itemize}

\begin{figure*}[t]
    \centering
    \includegraphics[width=\textwidth]{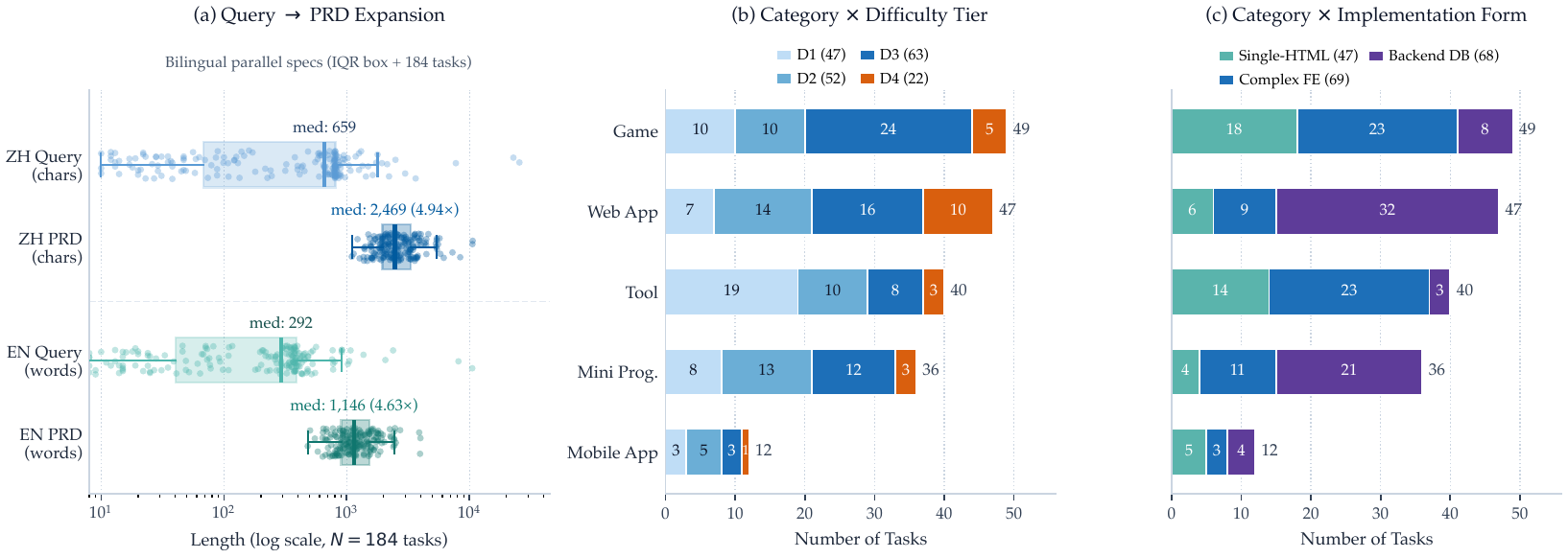}
    \caption{Statistical profile of the $184$ tasks in \bench{}: \textbf{(a)} log-scale length distributions and median expansion factors from raw user queries ($q$) to structured PRDs ($p$) across parallel Chinese (character) and English (word) releases; \textbf{(b)} task stratification across categories and difficulty tiers (D1--D4); and \textbf{(c)} task breakdown across categories and the three implementation forms.}
    \label{fig:task-dist}
\end{figure*}

Table~\ref{tab:composition} details the exact $5 \times 4$ joint distribution across categories and difficulty levels. To support both Chinese and international model ecosystems, \bench{} releases parallel bilingual specifications (\texttt{zh} and \texttt{en}). Across the $184$ tasks, the median Chinese query and PRD lengths are $659$ and $2{,}469$ characters (a median per-task PRD-to-query expansion ratio of $4.94\times$), while the parallel English specifications span a median of $292$ query words ($2{,}009$ characters) to $1{,}146$ PRD words ($7{,}408$ characters), a median word-level expansion of $4.63\times$ (Figure~\ref{fig:task-dist}a). Rather than paraphrasing the prompt, the PRD expands terse user intent into concrete page hierarchies, state rules, exception handling, and verifiable acceptance steps.

\begin{table}[t]
\centering
\small
\setlength{\tabcolsep}{8pt}
\renewcommand{\arraystretch}{1.1}
\begin{tabular}{lccccrr}
\toprule
\textbf{Category} & \textbf{D1} & \textbf{D2} & \textbf{D3} & \textbf{D4} & \textbf{\#Tasks} & \textbf{Share} \\
\midrule
Game         & 10 & 10 & 24 & \phantom{0}5 & 49 & 26.6\% \\
Web App      & \phantom{0}7 & 14 & 16 & 10 & 47 & 25.5\% \\
Tool         & 19 & 10 & \phantom{0}8 & \phantom{0}3 & 40 & 21.7\% \\
Mini Program & \phantom{0}8 & 13 & 12 & \phantom{0}3 & 36 & 19.6\% \\
Mobile App   & \phantom{0}3 & \phantom{0}5 & \phantom{0}3 & \phantom{0}1 & 12 & \phantom{0}6.5\% \\
\midrule
\textbf{\#Tasks} & 47 & 52 & 63 & 22 & \textbf{184} & \textbf{100.0\%} \\
\textbf{Share}   & 25.5\% & 28.3\% & 34.2\% & 12.0\% & 100.0\% & \\
\bottomrule
\end{tabular}
\caption{\bench{} task suite composition: joint distribution of $184$ query--PRD tasks across five application categories and four difficulty tiers (D1--D4).}
\label{tab:composition}
\end{table}

\subsection{Implementation Form}
\label{sec:benchmark:impl}

Orthogonal to application category and difficulty, each task maps to one of three \emph{implementation forms} (bound to a corresponding starter runtime template; Figure~\ref{fig:task-dist}c) derived from the interaction complexity and data-persistence requirements in its PRD, capturing infrastructure dependency rather than algorithmic difficulty:
\begin{itemize}[leftmargin=1.8em, itemsep=2pt, topsep=3pt]
    \item \textbf{Native single-HTML} ($47$ tasks, $25.5\%$; \texttt{vanilla} template): Core functionality is delivered in a self-contained native HTML/CSS/JavaScript bundle with no backend database (led by Game at $18$ and Tool at $14$).
    \item \textbf{Complex frontend} ($69$ tasks, $37.5\%$; \texttt{react-vite-tailwind} template): Multi-view component architecture, rich client-side state management, or interactive canvas/UI routing without server-side database persistence, concentrated in Game ($23$) and Tool ($23$, including $3$ H5 workflows), followed by Mini Program ($11$), Web App ($9$), and Mobile App ($3$).
    \item \textbf{Backend-persistence} ($68$ tasks, $37.0\%$; \texttt{nextjs-sqlite} template): Server-side persistent database storage (\texttt{has\_db=true}) required to support shared records, CRUD workflows, or multi-role business flows, concentrated in Web App ($32$) and Mini Program ($21$), alongside Game ($8$), Mobile App ($4$), and Tool ($3$); tasks relying solely on browser-local storage (\texttt{LocalStorage}, \texttt{IndexedDB}) are excluded from this tag.
\end{itemize}

\subsection{Construction Pipeline, Quality Control, and Contamination Resistance}
\label{sec:benchmark:pipeline}

\bench{} is constructed from a four-month window (June--September 2026) of real user requests on the Miaoda no-code application-generation platform through a five-stage pipeline governed by a single rule: \emph{preserve authentic user intent while constraining the specification to the minimal functional scope required to fulfill the core goal}.

\textbf{Stage 1: Semantic Query Deduplication.}
We embed raw user requests and deduplicate the pool by semantic similarity \emph{prior} to PRD synthesis and difficulty labeling, ensuring near-duplicate product requests cannot inflate any category or difficulty stratum during downstream sampling.

\textbf{Stage 2: Desensitization and Query--PRD Preparation.}
Every candidate request undergoes privacy and desensitization review removing personal names, company identifiers, internal URLs, phone numbers, and proprietary assets; no personally identifiable information (PII) enters the benchmark. Exposed queries are additionally paraphrased under a strict meaning-preservation constraint. A fixed-instruction LLM specification agent then generates the structured PRD around application goals, page/module hierarchy, core features, business rules, boundary conditions, and an action-oriented acceptance checklist. Different categories enforce domain-specific duties (page hierarchies and cross-page state rules for web apps; explicit inputs, transformations, and outputs for tools; core loop mechanics and win/lose conditions for games). Three prompt controls prevent specification drift: (i) \emph{intent preservation} (retaining explicit user goals without substitution), (ii) \emph{minimum viable scope} (admitting supporting infrastructure such as persistence only when the workflow cannot complete without it, and explicitly listing out-of-scope extensions), and (iii) \emph{zero clarification round-trips} (resolving underspecified defaults conservatively while remaining framework-agnostic).

\textbf{Stage 3: Difficulty Annotation and Balanced Downsampling.}
Each query--PRD pair is labeled D1--D4 via the $(S, L)$ rubric of Section~\ref{sec:benchmark:difficulty}, and the pool is stratified-downsampled to achieve balanced representation across categories and difficulty tiers.

\textbf{Stage 4: Environment Compatibility Filtering.}
We exclude tasks requiring external capabilities that neither a hermetic container harness nor an automated browser judge can authentically exercise: construction-side exclusions filter out live third-party paid APIs, payment gateways, SMS/WeChat OAuth login, e-commerce fulfillment, and commercial map SDKs; evaluation-side exclusions filter out microphone speech recognition, audio synthesis/playback verification, physical camera capture, and OS-level hardware hooks. Joint downsampling and compatibility filtering yield the final $184$ tasks; accordingly, category shares reflect deliberate stratification rather than raw production traffic frequencies.

\textbf{Stage 5: Contamination Control.}
Because tasks originate from private commercial request logs rather than public repositories or web scrapes, conventional training-set leakage routes are closed by construction: (1) \emph{proprietary provenance}---source traffic has never been published online in any form; (2) \emph{recent collection window}---requests were sampled from production logs between June and September 2026, post-dating the pretraining cutoffs of most evaluated models; and (3) \emph{desensitized paraphrasing and fresh PRD synthesis}---neither verbatim user text nor pre-existing public specification documents appear in the suite.

\section{Application Generation Harness}
\label{sec:harness}

\begin{figure*}[t]
    \centering
    \includegraphics[width=\textwidth]{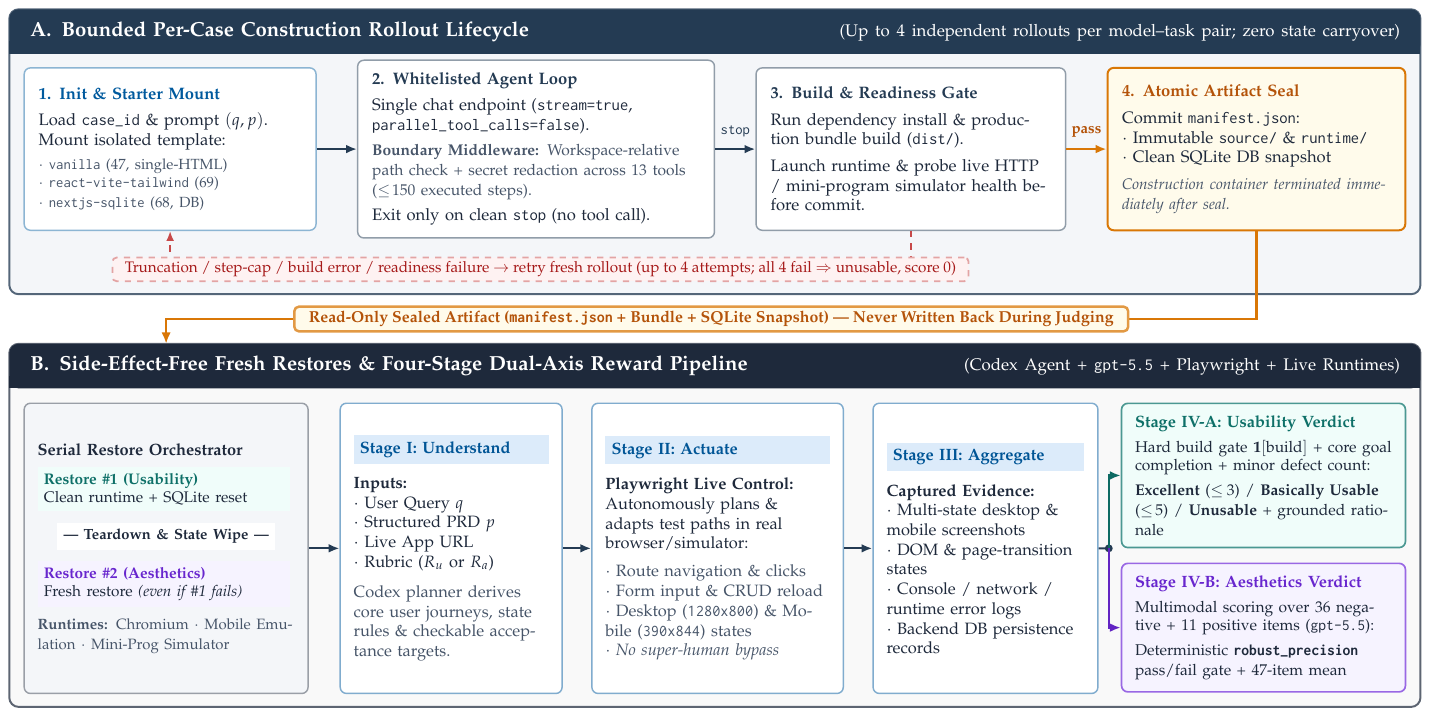}
    \caption{Execution lifecycle in \bench{}: \textbf{(A)} bounded per-case construction rollout into an immutable sealed artifact with up to four attempts; \textbf{(B)} side-effect-free serial fresh restores driving the four-stage interactive dual-axis reward agent.}
    \label{fig:harness-reward}
\end{figure*}

\bench{} reimplements the Code Arena harness specification to turn each task into a \emph{sealed application artifact} via a strictly bounded per-case rollout, and subsequently serves or evaluates that artifact from clean, side-effect-free restores (Figure~\ref{fig:harness-reward}). Two architectural commitments ensure that benchmark scores measure the underlying model rather than bespoke agent scaffolding or evaluation leakage: a minimal, uniform \emph{model-visible interface} and strict physical isolation between construction and judging.

\subsection{Bounded, Sealed Construction Rollout}
\label{sec:harness:arch}
\label{sec:harness:interface}

Each rollout executes inside a fresh isolated container initialized from the category template's starter workspace, carrying over zero state across tasks or attempts. The first conversation turn contains exactly two messages: a \texttt{system} message rendering the template's build instructions and a \texttt{user} message concatenating the query and structured PRD (\texttt{"\{query\}\textbackslash n\textbackslash nProduct requirements:\textbackslash n\{prd\}"}), accompanied by reference assets for multimodal tasks. No evaluation rubric, difficulty tier, or reference implementation is ever exposed to the builder model.

The model interacts exclusively through a single OpenAI-compatible Chat Completions endpoint (\texttt{stream=true}, \texttt{tool\_choice=auto}, \texttt{parallel\_tool\_calls=false}) using the template's whitelisted JSON-Schema tool set. For the primary \texttt{react-vite-tailwind} template, $13$ tools are exposed across three groups:
\begin{itemize}[leftmargin=1.8em, itemsep=2pt, topsep=3pt]
    \item \emph{Workspace file operations ($7$):} \texttt{read\_file}, \texttt{create\_file}, \texttt{edit\_file}, \texttt{delete\_file}, \texttt{list\_files}, \texttt{grep\_files}, and \texttt{glob\_files};
    \item \emph{Dependency and build validation ($2$):} \texttt{install\_npm\_packages} and \texttt{build\_project};
    \item \emph{External research and media ($4$):} \texttt{web\_search}, \texttt{web\_fetch}, \texttt{fetch\_media}, and \texttt{generate\_image}.
\end{itemize}
The template reserves \texttt{src/App.tsx} as the application entry point, forbids direct manual overwrites of protected scaffold files (\texttt{package.json}, \texttt{vite.config.ts}), and caps execution at \texttt{MAX\_TOOL\_STEPS}${=}150$ sequential executed tool calls (distinguishing an executed tool step from a model completion turn, where transient HTTP retries do not consume step budget). There is no hidden planner, memory condensation, or multi-session continuation.

The agent loop terminates only when the model emits a \texttt{stop} completion with no pending tool call. At termination, the harness runs package installation, production bundling, and a live HTTP/runtime readiness probe. Any missing terminal reason, \texttt{length} or \texttt{content\_filter} truncation, build error, or failed readiness check marks the rollout unsuccessful. Claiming ``done'' in prose is never sufficient: a rollout succeeds if and only if the worker atomically commits a \texttt{manifest.json} sealing the verified \texttt{source} and \texttt{runtime} directories (plus a clean SQLite database snapshot for stateful templates).

\subsection{Fresh Restores, Per-Category Runtimes, and Isolation Boundaries}
\label{sec:harness:runtimes}

Serving and evaluation never attach to a live construction container. Instead, each evaluation pass restores the sealed artifact from scratch into a throwaway runtime---resetting the SQLite snapshot to its initial sealed state for backend-persistence applications---and never writes back to the rollout slot. When both usability and aesthetics are evaluated, the outer orchestrator executes them serially as
\[
\text{Fresh Restore}_1 \xrightarrow{\text{Usability Judge}} \text{Teardown} \longrightarrow \text{Fresh Restore}_2 \xrightarrow{\text{Aesthetics Judge}} \text{Teardown},
\]
sharing no running process, browser session, reasoning context, screenshot buffer, or writable filesystem state. Notably, the aesthetics judge executes even when usability fails or is incomplete, ensuring the two axes remain statistically and operationally independent.

Templates bind each of the five categories to an execution runtime where ``does it build and launch'' acts as a hard gate: browser-runtime templates (Web App, Tool, Game) build and serve the production bundle under a pinned Playwright/Chromium stack; Mobile App templates enforce smartphone viewport and touch emulation; and Mini Program templates execute inside a dedicated mini-program simulator enforcing platform navigation and package rules. Isolation is enforced at the tool boundary during rollout: all file paths must remain workspace-relative (rejecting path traversal, symlinks, and excluded system directories), and all tool outputs pass through secret redaction so provider keys, host paths, Docker sockets, and sibling cases remain invisible.

\section{Dual-Axis Reward Agent}
\label{sec:reward}

\subsection{Four-Stage Interactive Verification Architecture}
\label{sec:reward:arch}

Unlike evaluators relying on static code inspection, reference screenshot similarity, or single-turn VLM impressions, the \bench{} reward agent evaluates a \emph{deployed and reachable} application by actively operating it in a real browser. For each restored artifact, the agent receives the user query $q$, the structured PRD $p$, the live application URL, and the axis-specific rubric ($R_u$ or $R_a$). Its architecture decouples high-level verification planning from low-level browser actuation across four layers: \textbf{Codex} as the core reasoning and planning agent, a multimodal \textbf{LLM/VLM} backbone (\texttt{gpt-5.5}) for visual and behavioral scoring, \textbf{Playwright} for programmatic browser control, and a real \textbf{Chromium/Simulator} runtime.

Verification proceeds through four stages:
\begin{enumerate}[leftmargin=1.8em, itemsep=2pt, topsep=3pt]
    \item \textbf{Task understanding:} Synthesize $q$, $p$, and the rubric to identify core user journeys, required state mutations, and expected visual/functional outcomes.
    \item \textbf{Interactive verification:} Autonomously plan and execute test trajectories---navigation, form input, button clicks, state submissions, CRUD reloads, and multi-viewport resizing---adapting subsequent actions dynamically to observed DOM and visual feedback.
    \item \textbf{Evidence aggregation:} Collect structured execution logs, console/network errors, database/state persistence checks, and multi-state desktop and mobile screenshots.
    \item \textbf{Reward generation:} Emit discrete tier verdicts and item-level checklist scores, each paired with an auditable rationale grounded in captured interaction evidence.
\end{enumerate}
Crucially, functional credit requires completing target workflows through normal user interaction---not merely rendering inert UI buttons on a landing page.

\subsection{Usability Policy: Three Levels over Real Interaction}
\label{sec:reward:usability}

The usability judge measures functional completeness and requirement adherence over real interaction, mapping each application to three discrete tiers: \textbf{unusable}, \textbf{basically usable}, and \textbf{excellent}.
\begin{itemize}[leftmargin=1.8em, itemsep=2pt, topsep=3pt]
    \item \textbf{Unusable:} Assigned whenever a primary user goal cannot be completed. Concretely, any of the following defects triggers an immediate \emph{unusable} verdict: (i) a core workflow, interaction loop, authentication flow, or state mutation is broken or blocked; (ii) a \texttt{with-backend} task lacks working persistent storage; (iii) more than half of explicit multimodal requirements are unmet; (iv) login failure blocks access to core pages, or the app renders an unrecoverable blank/error screen; (v) an explicitly requested interface language is ignored; (vi) severe UI/navigation occlusion prevents operating core controls; (vii) controls respond only after non-standard workarounds (e.g., manual page refresh or blind clicks) prior to completing any core journey; or (viii) non-core broken features exceed five.
    \item \textbf{Excellent:} Requires all core user goals and PRD feature points to succeed end-to-end (including verified create/read/update/delete persistence where specified), full compliance with multimodal, backend, authentication, language, and stability requirements, and at most \emph{three} minor non-core defects.
    \item \textbf{Basically usable:} Covers applications whose core user workflow succeeds end-to-end but that exhibit four to five minor non-core defects or require occasional non-standard recovery after the primary journey is intact.
\end{itemize}
At the benchmark level, an application counts as \textbf{usable} if its verdict is either \emph{excellent} or \emph{basically usable}, and buildability acts as a hard gate ($S_u = \mathbf{1}[\text{build}] \cdot \sum_d w_d s_d$): any build, launch, or readiness failure zeroes the functional score. Alongside the three-tier judge, we release a streamlined binary \textbf{usable/unusable} screening policy (v1.6) that enforces real interactive probing, permits equivalent backend state inspection while forbidding super-human shortcuts (such as directly mutating game canvas state to bypass broken controls), and outputs a single-line JSON verdict.

\subsection{Aesthetics Policy and Dual-Axis Aggregation}
\label{sec:reward:aesthetics}
\label{sec:reward:aggregation}

Functional completion alone does not make an application acceptable to end users. Grounded in the same live restoration flow, the aesthetics judge inspects the home screen, primary subpages, and key interaction states across fixed desktop (\texttt{1280x800}) and mobile (\texttt{390x844}) viewports, applying a versioned nine-dimension, $47$-item checklist distilled from production design reviews:
\begin{enumerate}[leftmargin=1.8em, itemsep=1pt, topsep=3pt]
    \item \texttt{layout\_hierarchy} ($4$ items): visual flow, spatial grouping, alignment, and structural balance;
    \item \texttt{content\_quality} ($5$ items): information density, copy completeness, absence of raw placeholders/lorem ipsum, and media integrity;
    \item \texttt{color\_quality} ($4$ items): palette harmony, contrast legibility, semantic color usage, and restraint;
    \item \texttt{typography\_craft} ($4$ items): type scale hierarchy, line-height/measure readability, and font pairing;
    \item \texttt{craftsmanship\_finish} ($5$ items): component polish, border/shadow consistency, icon/image rendering, and absence of clipping/overflow;
    \item \texttt{expressive\_aesthetics} ($9$ items): domain-appropriate stylistic identity, thematic coherence, and visual atmosphere;
    \item \texttt{cross\_page\_consistency} ($3$ items): unified design tokens, navigation chrome, and responsive continuity across desktop and mobile viewports;
    \item \texttt{global\_aesthetic\_quality} ($2$ items): overall visual completeness and absence of jarring composition failures;
    \item \texttt{visual\_strengths} ($11$ items, \emph{sole positive dimension}): presence of deliberate visual highlights, bespoke hero/focal subjects, domain-tailored data visualization or illustration motifs, and crafted micro-layouts.
\end{enumerate}

The first eight dimensions comprise $36$ \emph{negative} (defect-avoidance) items, whereas \texttt{visual\_strengths} comprises $11$ \emph{positive} (highlight-presence) items. Consequently, an evaluable page with zero visual defects but zero deliberate visual highlights attains a structural baseline mean of $36 / 47 \times 100 = 76.60$. Because defect avoidance alone does not signify good design, the primary binary aesthetic verdict is derived deterministically from the checklist via our strict two-stage \texttt{robust\_precision} gating policy: an application is labeled \textbf{positive} (aesthetic pass) if and only if it is evaluable (non-blank), avoids disqualifying negative-dimension defects across first-screen presentation, content, responsive adaptation, and cross-page consistency, \emph{and} clears the positive-evidence threshold on \texttt{visual\_strengths}. Blank or unrenderable deliveries emit \texttt{unavailable\_blank} and count as negative ($0$ score, fail).

Usability and aesthetics are maintained as independent policies keyed by \texttt{(benchmark\_version, judge\_key, model\_key, case\_id)} with separate prompts, schemas, and cached manifests, reported over the full $184$-task denominator:
\[
\texttt{usable\_rate} = \frac{\#\text{usable}}{\#\text{cases}}, \qquad
\texttt{positive\_rate} = \frac{\#\text{positive}}{\#\text{cases}},
\]
governed by the exact accounting identities $\#\text{usable} + \#\text{unusable} + \#\text{incomplete} = \#\text{cases}$ and $\#\text{positive} + \#\text{negative} + \#\text{incomplete} = \#\text{cases}$, where \emph{incomplete} denotes an unsubmitted judge manifest (infrastructure or parsing failure) rather than a valid negative verdict. Keeping the axes separate preserves the distinction between ``functional but visually generic'' and ``visually polished but functionally broken.''

\subsection{Human Assessment of Automatic Evaluation}
\label{sec:reward:reliability}

To establish the operational scope within which automated verdicts are trustworthy, we audit the reward agent against human evaluation across all $N = 184$ applications generated by Kimi K3---the strongest overall system on usable delivery ($91.3\%$) and the top performer on the hardest D4 tier ($86.4\%$ usable, $40.9\%$ excellent)---with all $184$ applications included and zero excluded cases. Auditing the strongest builder tests the judge in the non-trivial regime where applications actually launch and render rich interfaces rather than failing trivially at build time. The human assessment was conducted by a panel of over ten application-evaluation specialists strictly scoring against the task rubrics. Throughout evaluation, specialists operated under strict model-blind, user-facing isolation: they were blinded to the generating model's identity and observed only the evaluation rubric alongside the live rendered web/application interface visible to an ordinary end user, with zero access to model metadata, source code, build logs, or rollout trajectories. Every task was independently scored by multiple specialists and consolidated into a final human reference label via majority vote. Crucially, the usability and aesthetics studies follow two distinct empirical protocols and support correspondingly bounded claims (Table~\ref{tab:agreement}; supplementary single-end counts and formulas in Appendix~\ref{app:reliability}).

\textbf{Usability: Human--Machine Binary Agreement.}
Human raters independently evaluate each deployed application on both desktop (PC) and mobile viewports along the three-level scale (\emph{excellent} $>$ \emph{basically usable} $>$ \emph{unusable}). Mirroring production acceptance---where an application failing on either endpoint cannot ship as usable---each application's joint human rating is obtained by taking the worse of its PC and mobile ratings, after which \emph{excellent} and \emph{basically usable} are grouped into the binary \textbf{usable} class (so failure on either endpoint renders the application \textbf{unusable}). Against the original automatic binary labels ($168$ usable, $16$ unusable), human merged labels ($152$ usable, $32$ unusable) agree on \textbf{$162 / 184$ applications ($88.04\%$)}, with $22$ disagreements ($11.96\%$). As shown by the confusion counts in Table~\ref{tab:agreement}, the $22$ disagreements are asymmetric: $19$ applications are rated usable automatically but unusable by humans (false positives under human merge), whereas only $3$ are rated unusable automatically but usable by humans. Derived from these aggregate binary counts, the automatic \emph{usable} verdict achieves a binary precision of $149 / 168 = 88.69\%$ and a binary recall of $149 / 152 = 98.03\%$. Because this study merges \emph{excellent} and \emph{basically usable} into a single positive class, the $88.04\%$ agreement validates \emph{usable vs.\ unusable} screening rather than fine-grained \emph{excellent vs.\ basically usable} boundary separation, and the $19$ machine-optimistic cases motivate continued human review on disputed or borderline deliveries.

\textbf{Aesthetics: Label Stability under Human Checklist Error Auditing.}
For aesthetics, human auditors review checklist entries originally marked active (\texttt{check=1}) by the automatic judge on desktop and mobile viewports, flagging erroneous positive item triggers while holding all originally inactive entries (\texttt{check=0}), unflagged \texttt{check=1} entries, page-access states, and the aggregation function fixed. Using a deterministic item-index mapping, PC-specific and mobile-specific human corrections (flipping flagged \texttt{check=1} items to \texttt{0}) are applied separately to the original joint checklist; each corrected checklist is re-mapped through the identical \texttt{predictAesthetic(result, 'robust\_precision')} policy, and the worse of the two resulting binary labels is retained. Under this audit-and-remapping protocol, \textbf{$182 / 184$ original binary aesthetic labels remain unchanged ($98.91\%$)}, with only $2$ applications shifting from negative to positive and $0$ shifting from positive to negative (Table~\ref{tab:agreement}, right).

We emphasize the exact methodological interpretation of this $98.91\%$ figure: it measures \emph{binary verdict stability under human correction of audited \texttt{check=1} entries} given a fixed mapping policy. Because unmodified checklist inputs and the mapping rule itself are inherited across the recalculation, it \emph{does not} measure agreement with independent holistic human aesthetic ratings, item-level rationale accuracy, recall over potential missed detections among entries originally marked \texttt{check=0}, or validity of the continuous $47$-item mean. Taken together, the $88.04\%$ binary usability agreement and $98.91\%$ aesthetic label stability provide bounded empirical support for deploying the reward agent for large-scale model screening and comparative benchmarking in the studied setting, paired with targeted human auditing of boundary cases.

\begin{table}[t]
\centering
\small
\setlength{\tabcolsep}{4pt}
\renewcommand{\arraystretch}{1.12}
\begin{tabular*}{\textwidth}{@{\extracolsep{\fill}}lrrrr@{}}
\toprule
\textbf{Dimension \& Protocol ($N=184$, Kimi K3)} & \textbf{Human Pos/Neg} & \textbf{Match/Total} & \textbf{Diff.} & \textbf{Rate (\%)} \\
\midrule
Usability: binary agreement (usable vs.\ unusable) & $152 / 32$ & $162 / 184$ & $22$ & \textbf{88.04} \\
Aesthetics: label stability after \texttt{check=1} audit & $71 / 113$ & $182 / 184$ & $2$ & \textbf{98.91} \\
\bottomrule
\end{tabular*}

\vspace{6pt}

\begin{tabular*}{\textwidth}{@{\extracolsep{\fill}}lcccc@{}}
\toprule
\textbf{2$\times$2 Confusion Counts (Auto / Human)} & \textbf{Pos / Pos} & \textbf{Pos / Neg} & \textbf{Neg / Pos} & \textbf{Neg / Neg} \\
\midrule
Usability (Auto vs.\ Human PC+Mobile worst-case) & $149$ & $19$ & $3$ & $13$ \\
Aesthetics (Auto vs.\ Post-audit re-mapped label) & $69$ & $0$ & $2$ & $113$ \\
\bottomrule
\end{tabular*}
\caption{Human assessment of the automatic evaluator across all $184$ Kimi K3 applications (no excluded cases). \textbf{Top:} summary agreement and label-stability rates. \textbf{Bottom:} exact $2{\times}2$ confusion counts (\emph{Auto / Human}). For usability, binary precision on the \emph{usable} class derived from summary counts is $149/168 = 88.69\%$ and recall is $149/152 = 98.03\%$. Single-endpoint usability breakdowns (PC $93.48\%$, Mobile $89.13\%$) are reported in Appendix~\ref{app:reliability}.}
\label{tab:agreement}
\end{table}

\section{Experiments}
\label{sec:experiments}

\subsection{Experimental Setup}
\label{sec:experiments:setup}

\textbf{Unified Reference Scaffold.}
All models are evaluated under a single fixed construction scaffold running on our Code Arena harness (Section~\ref{sec:harness}), ensuring score differences reflect model capability rather than custom prompt or workflow engineering. Every model receives the identical template system prompt, the concatenated query--PRD user message, the $13$-tool schema (for \texttt{react-vite-tailwind} tasks) or corresponding category runtime tools, a strict ceiling of \texttt{MAX\_TOOL\_STEPS}${=}150$ sequential tool steps, streaming tool-call assembly (\texttt{stream=true}, \texttt{tool\_choice=auto}, \texttt{parallel\_tool\_calls=false}), and up to $4$ HTTP request retries per turn with full uncondensed conversation history.

\textbf{Evaluated Models.}
We evaluate nine frontier reasoning and coding models spanning leading open-weight and proprietary families, including three capacity tiers within a single open-weight generation: \textbf{Qwen3.8-Max}, \textbf{Qwen3.8-Flash}, \textbf{Qwen3.8-27B}, \textbf{Kimi K3}, \textbf{Claude Opus 4.8}, \textbf{HY4-Preview}, \textbf{DeepSeek-V4-Pro-0813}, \textbf{DeepSeek-V4-Flash-0731}, and \textbf{GLM-5.3}. No model receives model-specific prompt tuning (per-model endpoint and decoding details in Appendix~\ref{app:infer}).

\textbf{Rollout Budget and Full-Denominator Accounting.}
Every model is evaluated across all $184$ tasks ($9 \times 184 = 1{,}656$ model--task pairs). For each model--task pair, the harness permits up to four independent construction rollout attempts and selects the \emph{first} attempt that successfully builds, passes runtime readiness, and commits a sealed \texttt{manifest.json} for downstream evaluation (subsequent attempts are skipped once a valid artifact is sealed, so the judge never selects best-of-$4$ over reward scores). That single sealed application is then judged serially on usability and aesthetics from independent fresh restores using a pinned judge backbone (Codex agent + \texttt{gpt-5.5} at \texttt{xhigh} reasoning effort + Playwright/Chromium). We report four orthogonal metrics over the full $184$-task denominator: \textbf{Excellent Rate} ($\%$), \textbf{Usable Rate} ($\%$, equal to excellent $+$ basically usable), \textbf{Aesthetic Mean} ($47$-item score on a $0$--$100$ scale, with failed/blank deliveries scored $0$), and \textbf{Aesthetic Pass Rate} ($\%$, under the \texttt{robust\_precision} gate). \emph{Generation failures are never dropped from any denominator}: if all four rollout attempts for a task fail to build and commit a valid \texttt{manifest.json}, the task is recorded as \emph{unusable} with aesthetic score $0$ and aesthetic label \emph{fail}. Excluding build failures would artificially inflate scores for brittle models and obscure hard-tail delivery collapse.

\subsection{Main Results}
\label{sec:experiments:main}

\begin{figure*}[t]
    \centering
    \includegraphics[width=\textwidth]{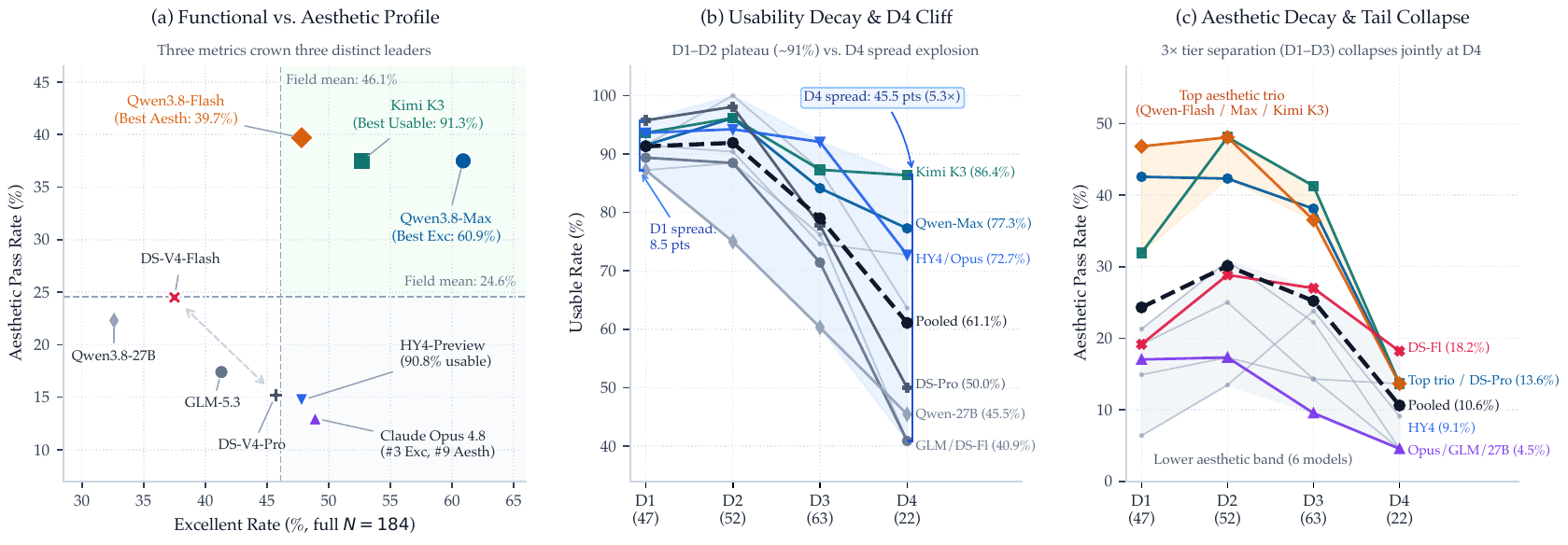}
    \caption{Visualizing axis divergence and complexity scaling across nine frontier models over all $N=184$ tasks: \textbf{(a)} joint functional excellence vs.\ aesthetic pass profile, highlighting the three distinct metric leaders and cross-axis divergence; \textbf{(b)} per-model and pooled usability degradation across difficulty tiers D1--D4, showing the D1--D2 plateau and the $5.3\times$ spread expansion at D4 ($8.5 \rightarrow 45.5$ points); \textbf{(c)} per-model and pooled aesthetic pass degradation, illustrating $3\times$ tier separation on D1--D3 followed by joint collapse at D4.}
    \label{fig:scatter-decay}
\end{figure*}

Table~\ref{tab:main} presents the four headline metrics across all nine models, and Table~\ref{tab:percat} decomposes usability across the five application categories. Four structural observations stand out (visualized in Figure~\ref{fig:scatter-decay}):

\begin{table}[t]
\centering
\small
\renewcommand{\arraystretch}{1.12}
\begin{tabular*}{\textwidth}{@{\extracolsep{\fill}}lcccc@{}}
\toprule
\textbf{Model} & \textbf{Excellent (\%)} & \textbf{Usable (\%)} & \textbf{Aesthetic Mean} & \textbf{Aesthetic Pass (\%)} \\
\midrule
Qwen3.8-Max             & \textbf{60.9} & 88.6 & 84.54 & 37.5 \\
Kimi K3                 & 52.7 & \textbf{91.3} & 83.38 & 37.5 \\
Claude Opus 4.8         & 48.9 & 83.2 & 77.73 & 13.0 \\
HY4-Preview             & 47.8 & 90.8 & 77.31 & 14.7 \\
Qwen3.8-Flash           & 47.8 & 89.1 & \textbf{84.90} & \textbf{39.7} \\
DeepSeek-V4-Pro-0813    & 45.7 & 84.8 & 77.41 & 15.2 \\
GLM-5.3                 & 41.3 & 77.2 & 76.61 & 17.4 \\
DeepSeek-V4-Flash-0731  & 37.5 & 78.3 & 81.09 & 24.5 \\
Qwen3.8-27B             & 32.6 & 69.6 & 75.82 & 22.3 \\
\midrule
\textbf{Field Mean}     & 46.1 & 83.6 & 79.87 & 24.6 \\
\bottomrule
\end{tabular*}
\caption{Main results on \bench{} over the full $184$-task denominator per model (up to $4$ construction rollout attempts per task, evaluating the first valid sealed build; cases where all $4$ attempts fail count as \emph{unusable} with aesthetic score $0$ and fail label). \emph{Usable} $=$ \emph{Excellent} $+$ \emph{Basically usable}. \emph{Aesthetic Mean} averages the $47$ checklist items (defect-free neutral reference: $36/47 = 76.60$); \emph{Aesthetic Pass} applies the two-stage \texttt{robust\_precision} gate. The four metrics crown \textbf{three different leaders} (bold); rows are ordered by Excellent Rate, and no composite average is reported.}
\label{tab:main}
\end{table}

\textbf{1. Four Metrics Crown Three Different Leaders.}
Qwen3.8-Max achieves the highest excellent rate ($60.9\%$, $112/184$), Kimi K3 achieves the highest usable rate ($91.3\%$, $168/184$), and Qwen3.8-Flash leads both aesthetic mean ($84.90$) and aesthetic pass rate ($39.7\%$, $73/184$). Decomposing the raw task counts reveals why excellence and usability reverse order at the top: Qwen3.8-Max produces $112$ excellent, $51$ basically usable, and $21$ unusable applications, whereas Kimi K3 produces $97$ excellent, $71$ basically usable, and only $16$ unusable applications. Qwen3.8-Max wins full-standard completion by $+15$ tasks, while Kimi K3 wins failure avoidance by $-5$ outright failures. Aesthetics dissociates even more dramatically from functionality: Claude Opus 4.8 ranks third on excellence ($48.9\%$) yet \emph{last} in the entire field on aesthetic pass rate ($13.0\%$, $24/184$), and HY4-Preview ranks a close second on usability ($90.8\%$) while placing eighth on aesthetic pass ($14.7\%$). Similarly, within the DeepSeek-V4 family, the Pro variant is the stronger functional builder ($45.7\%$ vs.\ $37.5\%$ excellent), whereas the Flash variant achieves substantially stronger visual pass rates ($24.5\%$ vs.\ $15.2\%$).

\textbf{2. Aesthetic Pass Rate Separates Models Where Checklist Mean Compresses Them.}
Model-average checklist means cluster into two narrow bands---an upper band ($81.09$--$84.90$: Qwen3.8-Flash, Qwen3.8-Max, Kimi K3, DeepSeek-V4-Flash) and a lower band ($75.82$--$77.73$ across the remaining five models). Within the upper band, Qwen3.8-Flash edges Qwen3.8-Max by just $0.36$ mean points and $4$ passed tasks ($73$ vs.\ $69$, with Kimi K3 also at $69$), a margin too small to claim decisive visual superiority among the top trio. Across the full field, however, the binary gate separates the top tier ($37.5\%$--$39.7\%$) from the trailing tier ($13.0\%$--$17.4\%$) by nearly $3\times$, while exposing that even the best frontier model fails production visual standards on over $60\%$ of tasks.

\textbf{3. Capability Is a Multi-Axis Profile, Not a Monolithic Tier.}
Against the field averages ($46.1\%$ excellent, $83.6\%$ usable, $79.87$ aesthetic mean, $24.6\%$ aesthetic pass), only Qwen3.8-Max and Kimi K3 exceed the field mean on all four metrics. Other models exhibit pronounced specialization: Qwen3.8-Flash excels visually while sitting near the middle on excellence, whereas Claude Opus 4.8 and HY4-Preview exhibit strong functional engineering paired with conservative, visually generic UI output. Notably, open-weight models (the Qwen3.8 family and Kimi K3) match or surpass top proprietary systems across both axes.

\textbf{4. Application Category Barely Moves Usability.}
As shown in Table~\ref{tab:percat}, pooled usable rates across the five categories span only $3.4$ percentage points---from $82.1\%$ (Game) and $82.4\%$ (Mobile App) to $85.5\%$ (Mini Program)---an order of magnitude smaller than the $30.8$-point spread across difficulty tiers (Section~\ref{sec:analysis:divergence}). Within individual models, category rankings fluctuate without a universal bottleneck (e.g., Web is Kimi K3's strongest major category at $94\%$ but Qwen3.8-27B's weakest at $64\%$), demonstrating that task complexity rather than deployment category governs functional success.

\begin{table}[t]
\centering
\small
\renewcommand{\arraystretch}{1.1}
\begin{tabular*}{\textwidth}{@{\extracolsep{\fill}}lccccc@{}}
\toprule
\textbf{Model} & \textbf{Game ($49$)} & \textbf{Web ($47$)} & \textbf{Tool ($40$)} & \textbf{Mini Prog.\ ($36$)} & \textbf{Mobile App ($12$)} \\
\midrule
Qwen3.8-Max             & 88 & 92 & 90 & 86 & 83 \\
Kimi K3                 & 92 & 94 & 90 & 86 & \textbf{100} \\
Claude Opus 4.8         & 82 & 89 & 80 & 78 & 92 \\
HY4-Preview             & 90 & 92 & 88 & \textbf{97} & 83 \\
Qwen3.8-Flash           & 90 & 87 & 85 & \textbf{97} & 83 \\
DeepSeek-V4-Pro-0813    & 86 & 79 & 83 & 92 & 92 \\
GLM-5.3                 & 69 & 81 & 80 & 83 & 67 \\
DeepSeek-V4-Flash-0731  & 71 & 77 & 83 & 86 & 75 \\
Qwen3.8-27B             & 71 & 64 & 80 & 64 & 67 \\
\midrule
\textbf{Category Mean}  & 82.1 & 83.7 & 84.2 & 85.5 & 82.4 \\
\bottomrule
\end{tabular*}
\caption{Usable rate ($\%$) decomposed by application category, ordered by Table~\ref{tab:main}. Tool includes the five H5 tasks; Mobile App ($n=12$) has high per-case variance ($8.3$ points per task) and is reported for completeness. Pooled category means vary by only $3.4$ points ($82.1\%$--$85.5\%$).}
\label{tab:percat}
\end{table}

\section{Detailed Analysis}
\label{sec:analysis}

\subsection{Difficulty Stratification and the D4 Capability Cliff}
\label{sec:analysis:divergence}

Splitting results across difficulty labels D1--D4 ($47 / 52 / 63 / 22$ tasks; Table~\ref{tab:difficulty}) reveals that metric divergence is driven by a sharp capability cliff at high structural and logical complexity. Pooled across all nine models, usable delivery forms a high plateau across D1 ($91.3\%$) and D2 ($91.9\%$), erodes moderately at D3 ($79.0\%$), and plunges at D4 ($61.1\%$). Excellent delivery follows the same trajectory ($53.0\% \rightarrow 55.1\% \rightarrow 41.3\% \rightarrow 24.2\%$), and aesthetics degrades simultaneously at the hard tail (mean $81.8 \rightarrow 81.5 \rightarrow 79.8 \rightarrow 71.9$; pass rate $24.3\% \rightarrow 30.1\% \rightarrow 25.2\% \rightarrow 10.6\%$). Thus, D4 tasks do not exhibit a trade-off between function and polish; rather, complex multi-module state requirements degrade functional stability and visual completeness simultaneously.

\begin{table}[t]
\centering
\small
\renewcommand{\arraystretch}{1.1}
\begin{tabular*}{\textwidth}{@{\extracolsep{\fill}}lcccc@{}}
\toprule
\textbf{Pooled Metric (9 Models)} & \textbf{D1 ($47$)} & \textbf{D2 ($52$)} & \textbf{D3 ($63$)} & \textbf{D4 ($22$)} \\
\midrule
Usable Rate (\%)           & 91.3 & 91.9 & 79.0 & 61.1 \\
Excellent Rate (\%)        & 53.0 & 55.1 & 41.3 & 24.2 \\
Aesthetic Mean             & 81.8 & 81.5 & 79.8 & 71.9 \\
Aesthetic Pass Rate (\%)   & 24.3 & 30.1 & 25.2 & 10.6 \\
Cross-Model Usable Spread (pts) & \phantom{0}8.5 & 25.0 & 31.7 & \textbf{45.5} \\
\bottomrule
\end{tabular*}
\caption{Metrics pooled across all nine models by difficulty tier. ``Cross-Model Usable Spread'' measures the unrounded percentage-point range between the highest and lowest model usable rates within each tier ($87.2\%$--$95.7\%$ at D1, $75.0\%$--$100.0\%$ at D2, $60.3\%$--$92.1\%$ at D3, and $40.9\%$--$86.4\%$ at D4).}
\label{tab:difficulty}
\end{table}

Crucially, discriminative power concentrates heavily in D3 and D4. At D1, every evaluated model achieves between $87.2\%$ and $95.7\%$ usability---an $8.5$-point range that separates almost no one. At D4, the cross-model usable spread expands more than five-fold to $45.5$ points ($40.9\%$ for GLM-5.3 and DeepSeek-V4-Flash-0731 vs.\ $86.4\%$ for Kimi K3). This tail behavior explains the split leadership in Table~\ref{tab:main}: Qwen3.8-Max wins by breadth across easy-to-medium tasks---leading excellent rate on D1 ($63.8\%$), D2 ($76.9\%$), and D3 ($54.0\%$)---before dropping to $36.4\%$ excellent ($77.3\%$ usable) at D4, whereas Kimi K3 maintains unmatched robustness on D4 ($86.4\%$ usable, field-best $40.9\%$ D4 excellent), securing the overall usability crown.

\subsection{Aesthetics Concentration and Dimension Decomposition}
\label{sec:analysis:aesthetics}

Why does the $47$-item aesthetic mean span only $9.08$ points across nine diverse models ($75.82$--$84.90$) while the binary pass rate varies by $3\times$ ($13.0\%$--$39.7\%$)? Decomposing discrimination across the nine rubric dimensions (Table~\ref{tab:dim}) uncovers a clear structural mechanism. Because $36$ of the $47$ items test defect avoidance, any clean, non-broken layout starts near the $76.60$ neutral baseline. Across modern frontier models, elementary negative dimensions have largely saturated: pooled model means sit at $97.8$--$99.2$ on \texttt{typography\_craft}, $96.6$--$99.1$ on \texttt{cross\_page\_consistency}, and $93.9$--$98.9$ on \texttt{color\_quality}, contributing under $7\%$ of total weighted discrimination combined.

\begin{table}[t]
\centering
\small
\setlength{\tabcolsep}{8pt}
\renewcommand{\arraystretch}{1.1}
\begin{tabular}{lccc}
\toprule
\textbf{Aesthetic Dimension} & \textbf{\# Items} & \textbf{Cross-Model Mean Range} & \textbf{Discrimination Share} \\
\midrule
\texttt{visual\_strengths} (positive) & 11 & 27.8--54.7 & \textbf{55.6\%} \\
\texttt{expressive\_aesthetics}       & \phantom{0}9 & 86.5--94.6 & 13.6\% \\
\texttt{content\_quality}             & \phantom{0}5 & 86.7--97.6 & 10.2\% \\
\texttt{layout\_hierarchy}            & \phantom{0}4 & 80.7--88.9 & \phantom{0}6.1\% \\
\texttt{global\_aesthetic\_quality}   & \phantom{0}2 & 79.1--90.8 & \phantom{0}4.4\% \\
\texttt{craftsmanship\_finish}        & \phantom{0}5 & 91.3--95.4 & \phantom{0}3.9\% \\
\texttt{color\_quality}               & \phantom{0}4 & 93.9--98.9 & \phantom{0}3.8\% \\
\texttt{cross\_page\_consistency}     & \phantom{0}3 & 96.6--99.1 & \phantom{0}1.4\% \\
\texttt{typography\_craft}            & \phantom{0}4 & 97.8--99.2 & \phantom{0}1.0\% \\
\bottomrule
\end{tabular}
\caption{Weighted discrimination across the nine aesthetic dimensions ($47$ items total). Weighted discrimination equals each dimension's unrounded cross-model mean range multiplied by its item share ($\text{items}/47$); shares express percentage contribution to the $11.33$-point summed weighted range.}
\label{tab:dim}
\end{table}

Instead, \textbf{$55.6\%$ of all between-model aesthetic discrimination originates from the single positive dimension, \texttt{visual\_strengths}} ($6.30$ weighted points, more than $4\times$ the second-largest contributor \texttt{expressive\_aesthetics} at $13.6\%$). Models in the upper aesthetic band score $39.8$--$54.7$ on \texttt{visual\_strengths}, whereas models in the lower band score $27.8$--$32.4$ with zero overlap. Comparing Qwen3.8-Flash ($84.90$ mean, $39.7\%$ pass) against Claude Opus 4.8 ($77.73$ mean, $13.0\%$ pass) illustrates the asymmetry: of their $7.17$-point gap in overall aesthetic mean, approximately $6.30$ points come solely from \texttt{visual\_strengths} ($(54.7 - 27.8) \times 11/47$). In fact, Claude Opus 4.8 scores \emph{higher} than Qwen3.8-Flash on color quality, cross-page consistency, and global aesthetic quality, yet still fails the binary gate on $87\%$ of tasks because defect-free Tailwind scaffolding without intentional visual highlights does not clear the positive-evidence requirement.

Unlike usability, aesthetics also varies substantially across application categories: pooled across models, Game achieves the highest aesthetic pass rate ($36.5\%$, mean $84.0$) and Tool the lowest ($17.5\%$, mean $78.8$)---a $19.0$-point category spread compared with just $3.4$ points for usability. Remarkably, every one of the nine evaluated models achieves its highest per-category aesthetic score on Game, where canvas rendering, arcade HUDs, and explicit visual themes naturally elicit stronger visual identity than form-driven utility tools.

\subsection{Joint Difficulty\texorpdfstring{$\times$}{x}Category Matrices}
\label{sec:analysis:matrices}

Table~\ref{tab:matrix-joint} exposes the full $4 \times 5$ difficulty$\times$category grid of \texttt{usable}/\texttt{positive} pass rates for all nine models. Four fine-grained patterns reinforce our aggregate findings: (i) usability saturation on D1--D2 gives way to steep cell-level collapse in D3--D4 for weaker builders; (ii) reading left-hand numbers horizontally confirms flat cross-category usability, whereas reading right-hand numbers confirms consistent aesthetic peaks in the Game column; (iii) functional and aesthetic rates are uncorrelated cell-by-cell (e.g., HY4-Preview pairs $90\%$--$100\%$ usability cells with $0\%$ aesthetic pass across multiple Tool and Mini Program strata); and (iv) aesthetic passes are sparse outside leading models and Game tasks, collapsing near zero by D4.

\begin{table*}[t]
\centering
\setlength{\tabcolsep}{2.8pt}
\renewcommand{\arraystretch}{1.05}
\begin{tabular}{@{}c@{\hspace{6pt}}c@{\hspace{6pt}}c@{}}
\begin{tabular}[t]{@{}l@{\ }ccccc@{}}
\multicolumn{6}{@{}c@{}}{\footnotesize\textbf{Kimi K3}}\\
 & \scriptsize Web & \scriptsize Tool & \scriptsize Game & \scriptsize Mobi & \scriptsize Mini\\ \midrule
\scriptsize D1& \scriptsize \textcolor{red}{100}/\textcolor{red}{43} & \scriptsize 84/21 & \scriptsize \textcolor{red}{100}/30 & \scriptsize \textcolor{red}{100}/0 & \scriptsize \textcolor{red}{100}/\textcolor{red}{62}\\
\scriptsize D2& \scriptsize 93/43 & \scriptsize \textcolor{red}{100}/40 & \scriptsize \textcolor{red}{100}/\textcolor{red}{70} & \scriptsize \textcolor{red}{100}/\textcolor{red}{40} & \scriptsize 92/46\\
\scriptsize D3& \scriptsize 94/\textcolor{red}{44} & \scriptsize \textcolor{red}{88}/\textcolor{red}{12} & \scriptsize \textcolor{red}{92}/54 & \scriptsize \textcolor{red}{100}/\textcolor{red}{67} & \scriptsize 67/25\\
\scriptsize D4& \scriptsize \textcolor{red}{90}/0 & \scriptsize \textcolor{red}{100}/0 & \scriptsize 60/\textcolor{red}{40} & \scriptsize \textcolor{red}{100}/0 & \scriptsize \textcolor{red}{100}/\textcolor{red}{33}\\
\end{tabular} &
\begin{tabular}[t]{@{}l@{\ }ccccc@{}}
\multicolumn{6}{@{}c@{}}{\footnotesize\textbf{HY4-Preview}}\\
 & \scriptsize Web & \scriptsize Tool & \scriptsize Game & \scriptsize Mobi & \scriptsize Mini\\ \midrule
\scriptsize D1& \scriptsize \textcolor{red}{100}/14 & \scriptsize \textcolor{red}{100}/5 & \scriptsize 90/0 & \scriptsize 67/33 & \scriptsize 88/0\\
\scriptsize D2& \scriptsize 93/21 & \scriptsize 90/0 & \scriptsize 90/10 & \scriptsize \textcolor{red}{100}/0 & \scriptsize \textcolor{red}{100}/23\\
\scriptsize D3& \scriptsize \textcolor{red}{100}/19 & \scriptsize 62/\textcolor{red}{12} & \scriptsize \textcolor{red}{92}/33 & \scriptsize \textcolor{red}{100}/33 & \scriptsize \textcolor{red}{100}/17\\
\scriptsize D4& \scriptsize 70/\textcolor{red}{10} & \scriptsize 67/0 & \scriptsize \textcolor{red}{80}/20 & \scriptsize 0/0 & \scriptsize \textcolor{red}{100}/0\\
\end{tabular} &
\begin{tabular}[t]{@{}l@{\ }ccccc@{}}
\multicolumn{6}{@{}c@{}}{\footnotesize\textbf{Qwen3.8-Flash}}\\
 & \scriptsize Web & \scriptsize Tool & \scriptsize Game & \scriptsize Mobi & \scriptsize Mini\\ \midrule
\scriptsize D1& \scriptsize \textcolor{red}{100}/\textcolor{red}{43} & \scriptsize 79/\textcolor{red}{53} & \scriptsize \textcolor{red}{100}/50 & \scriptsize \textcolor{red}{100}/\textcolor{red}{67} & \scriptsize \textcolor{red}{100}/25\\
\scriptsize D2& \scriptsize \textcolor{red}{100}/\textcolor{red}{57} & \scriptsize \textcolor{red}{100}/\textcolor{red}{50} & \scriptsize \textcolor{red}{100}/60 & \scriptsize \textcolor{red}{100}/20 & \scriptsize \textcolor{red}{100}/38\\
\scriptsize D3& \scriptsize 94/19 & \scriptsize 75/0 & \scriptsize 83/\textcolor{red}{75} & \scriptsize 67/0 & \scriptsize \textcolor{red}{100}/17\\
\scriptsize D4& \scriptsize 50/\textcolor{red}{10} & \scriptsize \textcolor{red}{100}/\textcolor{red}{33} & \scriptsize \textcolor{red}{80}/20 & \scriptsize 0/0 & \scriptsize 67/0\\
\end{tabular} \\[10pt]
\begin{tabular}[t]{@{}l@{\ }ccccc@{}}
\multicolumn{6}{@{}c@{}}{\footnotesize\textbf{Qwen3.8-Max}}\\
 & \scriptsize Web & \scriptsize Tool & \scriptsize Game & \scriptsize Mobi & \scriptsize Mini\\ \midrule
\scriptsize D1& \scriptsize \textcolor{red}{100}/\textcolor{red}{43} & \scriptsize 95/37 & \scriptsize 90/\textcolor{red}{60} & \scriptsize 67/\textcolor{red}{67} & \scriptsize 88/25\\
\scriptsize D2& \scriptsize \textcolor{red}{100}/43 & \scriptsize 90/40 & \scriptsize \textcolor{red}{100}/30 & \scriptsize \textcolor{red}{100}/20 & \scriptsize 92/\textcolor{red}{62}\\
\scriptsize D3& \scriptsize 88/25 & \scriptsize \textcolor{red}{88}/\textcolor{red}{12} & \scriptsize 83/54 & \scriptsize \textcolor{red}{100}/\textcolor{red}{67} & \scriptsize 75/\textcolor{red}{33}\\
\scriptsize D4& \scriptsize 80/\textcolor{red}{10} & \scriptsize 67/\textcolor{red}{33} & \scriptsize \textcolor{red}{80}/20 & \scriptsize 0/0 & \scriptsize \textcolor{red}{100}/0\\
\end{tabular} &
\begin{tabular}[t]{@{}l@{\ }ccccc@{}}
\multicolumn{6}{@{}c@{}}{\footnotesize\textbf{DeepSeek-V4-Pro}}\\
 & \scriptsize Web & \scriptsize Tool & \scriptsize Game & \scriptsize Mobi & \scriptsize Mini\\ \midrule
\scriptsize D1& \scriptsize \textcolor{red}{100}/14 & \scriptsize 89/5 & \scriptsize \textcolor{red}{100}/30 & \scriptsize \textcolor{red}{100}/33 & \scriptsize \textcolor{red}{100}/12\\
\scriptsize D2& \scriptsize \textcolor{red}{100}/29 & \scriptsize \textcolor{red}{100}/20 & \scriptsize 90/0 & \scriptsize \textcolor{red}{100}/20 & \scriptsize \textcolor{red}{100}/15\\
\scriptsize D3& \scriptsize 75/12 & \scriptsize 50/0 & \scriptsize 83/25 & \scriptsize \textcolor{red}{100}/0 & \scriptsize 83/8\\
\scriptsize D4& \scriptsize 40/\textcolor{red}{10} & \scriptsize 67/\textcolor{red}{33} & \scriptsize 60/20 & \scriptsize 0/0 & \scriptsize 67/0\\
\end{tabular} &
\begin{tabular}[t]{@{}l@{\ }ccccc@{}}
\multicolumn{6}{@{}c@{}}{\footnotesize\textbf{Claude Opus 4.8}}\\
 & \scriptsize Web & \scriptsize Tool & \scriptsize Game & \scriptsize Mobi & \scriptsize Mini\\ \midrule
\scriptsize D1& \scriptsize 86/14 & \scriptsize 95/16 & \scriptsize \textcolor{red}{100}/20 & \scriptsize \textcolor{red}{100}/0 & \scriptsize 75/25\\
\scriptsize D2& \scriptsize 93/14 & \scriptsize 70/10 & \scriptsize 90/40 & \scriptsize \textcolor{red}{100}/20 & \scriptsize \textcolor{red}{100}/8\\
\scriptsize D3& \scriptsize 88/6 & \scriptsize 62/0 & \scriptsize 75/21 & \scriptsize \textcolor{red}{100}/0 & \scriptsize 58/0\\
\scriptsize D4& \scriptsize \textcolor{red}{90}/0 & \scriptsize 67/\textcolor{red}{33} & \scriptsize 60/0 & \scriptsize 0/0 & \scriptsize 67/0\\
\end{tabular} \\[10pt]
\begin{tabular}[t]{@{}l@{\ }ccccc@{}}
\multicolumn{6}{@{}c@{}}{\footnotesize\textbf{DeepSeek-V4-Flash}}\\
 & \scriptsize Web & \scriptsize Tool & \scriptsize Game & \scriptsize Mobi & \scriptsize Mini\\ \midrule
\scriptsize D1& \scriptsize 86/0 & \scriptsize 89/5 & \scriptsize 80/\textcolor{red}{60} & \scriptsize 67/0 & \scriptsize \textcolor{red}{100}/25\\
\scriptsize D2& \scriptsize \textcolor{red}{100}/36 & \scriptsize 80/10 & \scriptsize 80/30 & \scriptsize 80/20 & \scriptsize 92/38\\
\scriptsize D3& \scriptsize 81/38 & \scriptsize 62/0 & \scriptsize 71/42 & \scriptsize \textcolor{red}{100}/0 & \scriptsize 83/8\\
\scriptsize D4& \scriptsize 30/\textcolor{red}{10} & \scriptsize \textcolor{red}{100}/\textcolor{red}{33} & \scriptsize 40/\textcolor{red}{40} & \scriptsize 0/0 & \scriptsize 33/0\\
\end{tabular} &
\begin{tabular}[t]{@{}l@{\ }ccccc@{}}
\multicolumn{6}{@{}c@{}}{\footnotesize\textbf{GLM-5.3}}\\
 & \scriptsize Web & \scriptsize Tool & \scriptsize Game & \scriptsize Mobi & \scriptsize Mini\\ \midrule
\scriptsize D1& \scriptsize 86/29 & \scriptsize 89/11 & \scriptsize \textcolor{red}{100}/30 & \scriptsize 67/0 & \scriptsize 88/25\\
\scriptsize D2& \scriptsize 93/29 & \scriptsize 90/20 & \scriptsize 70/40 & \scriptsize \textcolor{red}{100}/0 & \scriptsize 92/23\\
\scriptsize D3& \scriptsize 94/12 & \scriptsize 62/0 & \scriptsize 62/25 & \scriptsize 33/0 & \scriptsize 75/8\\
\scriptsize D4& \scriptsize 40/0 & \scriptsize 33/0 & \scriptsize 40/20 & \scriptsize 0/0 & \scriptsize 67/0\\
\end{tabular} &
\begin{tabular}[t]{@{}l@{\ }ccccc@{}}
\multicolumn{6}{@{}c@{}}{\footnotesize\textbf{Qwen3.8-27B}}\\
 & \scriptsize Web & \scriptsize Tool & \scriptsize Game & \scriptsize Mobi & \scriptsize Mini\\ \midrule
\scriptsize D1& \scriptsize 71/14 & \scriptsize 95/16 & \scriptsize 90/50 & \scriptsize \textcolor{red}{100}/0 & \scriptsize 75/12\\
\scriptsize D2& \scriptsize 86/29 & \scriptsize 90/30 & \scriptsize 90/\textcolor{red}{70} & \scriptsize 60/20 & \scriptsize 46/8\\
\scriptsize D3& \scriptsize 62/38 & \scriptsize 25/\textcolor{red}{12} & \scriptsize 62/21 & \scriptsize 67/33 & \scriptsize 75/8\\
\scriptsize D4& \scriptsize 30/\textcolor{red}{10} & \scriptsize \textcolor{red}{100}/0 & \scriptsize 40/0 & \scriptsize 0/0 & \scriptsize 67/0\\
\end{tabular} \\
\end{tabular}
\caption{Per-model joint \emph{usability/aesthetics} pass-rate matrices ($\%$) over the full $N=184$ task denominators of Table~\ref{tab:composition} (incomplete runs remain in cell denominators as failures). Each cell reports \texttt{usable}/\texttt{positive} across difficulty tiers (rows D1--D4) and categories (Web, Tool, Game, Mobi${=}$Mobile App, Mini${=}$Mini Program). Red values highlight the highest non-zero rate across the nine models for that cell and axis. Small strata (Mobile App $n{=}12$, D4 $n{=}22$) carry high per-case variance.}
\label{tab:matrix-joint}
\end{table*}

\subsection{Qualitative Failure-Mode Attribution}
\label{sec:analysis:failures}

To understand why strong functional builders frequently fail the aesthetic gate, we conduct controlled side-by-side audits on identical tasks comparing Claude Opus 4.8 ($48.9\%$ excellent, $13.0\%$ aesthetic pass) against top-passing models across the $11$ positive \texttt{visual\_strengths} items. Two recurring failure modes emerge:

\textbf{1. Structurally Complete but Thematically Generic Scaffolding.}
On a weather-personality quiz (\texttt{miaoda\_008}), Opus 4.8 hits only $1/11$ positive items: it delivers a working input form over a plain pastel background with zero meteorological motif. On a corporate learning-and-development portal (\texttt{miaoda\_014}), it again hits $1/11$---rendering a clean dark-mode card grid where domain identity resides entirely in text copy, such that swapping the title would fit any SaaS boilerplate (notably, GLM-5.3 scores $0/11$ on the same task despite embedding stock photos, demonstrating that raw imagery without cohesive layout art direction does not establish a visual motif). On a student-achievement showcase (\texttt{miaoda\_037}), Opus 4.8 reaches $4/11$ via rounded stat cards and emoji badges yet lacks a focal visual subject, whereas Kimi K3 ($9/11$) and DeepSeek-V4-Flash-0731 ($8/11$) organize identical information around a bespoke space-cadet rocket motif and an illustrated growth timeline, respectively.

\textbf{2. Sub-Page Delivery Truncation.}
On a drone-fleet management platform (\texttt{miaoda\_019}), Opus 4.8 crafts a compelling flight-control aesthetic on its login and dashboard landing screens, but navigating into the core device-management route fails to render, truncating visual continuity across the primary workflow ($2/11$ positive items). Conversely, hitting positive items alone is insufficient if negative defects appear: DeepSeek-V4-Pro-0813 reaches $5/11$ positive items on \texttt{miaoda\_008} yet still fails the binary gate due to layout/adaptation violations, confirming that \texttt{robust\_precision} enforces a conjunctive standard over structural polish and intentional design highlights.

\subsection{Load-Bearing Choices in Reward-Agent Design}
\label{sec:analysis:reward-ablation}

The reward agent couples three deliberate design mechanisms: (i) \emph{active browser interaction} over live restored runtimes rather than static screenshot inspection, catching dead buttons, broken routes, and non-persisting forms; (ii) \emph{PRD-grounded feature checklists} rather than open-ended holistic impression scoring; and (iii) \emph{decoupled dual-axis policies} running in isolated restores so visual polish cannot mask broken logic (nor functional completeness excuse unstyled boilerplate). All policies, prompts, and schemas are modularized in the released harness to support component-level ablations and alternative VLM judge backbones.

\section{Discussion and Limitations}
\label{sec:discussion}
\label{app:limits}

\textbf{Operational Role of Automated Application Judging.}
\bench{} operationalizes the exact pre-delivery standards of a commercial application-generation platform: functional usability, full-standard excellence, and an aesthetic quality gate. Because open-ended application synthesis admits no canonical reference codebase to diff against---and exhaustive human evaluation across $9 \times 184 = 1{,}656$ applications is prohibitive for rapid iteration---an interactive reward agent provides a scalable, auditable alternative. Our $184$-application human assessment (Section~\ref{sec:reward:reliability}) defines the empirical boundary for using this evaluator in practice: $88.04\%$ binary usability agreement and $98.91\%$ post-audit aesthetic label stability support automated large-scale screening, relative model comparison, and reward-signal generation in the studied setting, while the remaining disagreements ($19$ machine-optimistic usability cases out of $184$) show that automated judging complements rather than eliminates targeted human review on contested or high-stakes cases.

\textbf{Limitations.}
Six boundaries qualify our findings and guide future extensions:
\begin{enumerate}[leftmargin=1.8em, itemsep=2pt, topsep=3pt]
    \item \emph{Stratified vs.\ raw traffic distribution:} Categories and D1--D4 tiers are balanced by design and filtered for container/browser compatibility (excluding third-party payment, OAuth, and audio/hardware hooks), so benchmark proportions enable clean cross-stratum comparison rather than mirroring raw production request shares.
    \item \emph{Rubric-versioned aesthetics:} Aesthetic pass rates are defined relative to the versioned $47$-item rubric and \texttt{robust\_precision} policy; tightening saturated negative items or revising positive thresholds can shift absolute pass rates even on fixed artifacts.
    \item \emph{Bounded scope of human validation:} Our human audit covers all $184$ outputs of a single strong builder (Kimi K3) under one judge/rubric version. Usability agreement ($88.04\%$) validates binary \emph{usable vs.\ unusable} decisions rather than three-tier \emph{excellent} precision, and aesthetic auditing ($98.91\%$) measures label stability under \texttt{check=1} error correction rather than recall over unflagged \texttt{check=0} defects, continuous aesthetic means, or independent holistic designer ratings across diverse model families.
    \item \emph{Single judge backbone:} All reported evaluations use Codex with \texttt{gpt-5.5}; substituting smaller or open-weight VLM backbones requires re-verifying calibration against the released human audit set.
    \item \emph{Reward-hacking exposure:} Open-sourcing judge prompts and aesthetic checklists creates potential for direct rubric gaming when used as reinforcement-learning rewards, motivating held-out private evaluation splits and periodic rubric evolution.
    \item \emph{Single-turn construction scope:} Tasks evaluate single-specification end-to-end delivery from $(q, p)$ without multi-turn user feedback or iterative requirement refinement.
\end{enumerate}

\section{Conclusion}
\label{sec:conclusion}

We introduced \bench{}, an end-to-end application-construction benchmark grounded in desensitized production requirements across web apps, tools, games, mini programs, and mobile apps. Pairing $184$ dual-specification (query + PRD) tasks with a sealed Code Arena construction harness and an interactive dual-axis reward agent reveals that functional usability and visual aesthetics are orthogonal capabilities: four metrics crown three different frontier leaders, model rankings are decided at the D4 complexity cliff rather than by application category, and aesthetic separation hinges on deliberate visual highlights rather than defect avoidance. We release the task suite, container harness, reward agent, and evaluation traces to advance research on product-grade coding agents.

\section*{Acknowledgments}
We thank the Miaoda engineering, product design, infrastructure, and quality-assurance teams at Baidu for supporting benchmark desensitization, container runtime engineering, aesthetic rubric distillation, and human evaluation auditing.

\bibliography{miaodabench}

\clearpage
\appendix

\section{Task Suite, Worked Example, and Aesthetics Rubric Structure}
\label{app:tasks}
\label{app:aesthetics}

\textbf{Task Artifacts.}
Each task record in \bench{} (\texttt{benchmark/v0/dataset.jsonl} and \texttt{dataset\_en.jsonl}) ships structured metadata and bilingual specifications: (1) \texttt{case\_id} and \texttt{app\_type} (\texttt{Web}, \texttt{Tool} [including \texttt{H5}], \texttt{Game}, \texttt{Mini Program}, or \texttt{Mobile App}); (2) runtime binding tags (\texttt{template\_id} among \texttt{vanilla}, \texttt{react-vite-tailwind}, or \texttt{nextjs-sqlite}; boolean \texttt{has\_db}; and \texttt{query\_difficulty} in D1--D4); (3) the desensitized natural-language user \texttt{query} $q$; and (4) the expanded seven-section structured \texttt{prd} $p$ enumerating application overview, target users/scenarios, page tree and module specifications, business rules, boundary/exception handling, action-level acceptance criteria, and explicit out-of-scope exclusions. During usability judging, the interactive reward agent derives core and non-core verification tables directly from $(q, p, \texttt{has\_db})$ under our three-tier operational rubric.

\textbf{Abridged Worked Example (\texttt{miaoda\_014}).}
The worked example box below illustrates how a concise $32$-word real-world prompt is expanded into an executable full-stack specification ($6{,}288$ characters in full) and evaluated interactively against core functional, database-persistence, and non-core stability gates (the same case analyzed visually in Section~\ref{sec:analysis:failures}).

\begin{tcolorbox}[
  enhanced,
  breakable,
  colback=qianfan_blue!3,
  colframe=qianfan_blue!55,
  boxrule=0.75pt,
  arc=2.5pt,
  left=9pt, right=9pt, top=7pt, bottom=7pt,
  title={\small\textbf{Worked Benchmark Task Example: \texttt{miaoda\_014} (\texttt{Web}, \texttt{D2}, \texttt{nextjs-sqlite}, \texttt{has\_db=true})}},
  coltitle=white,
  colbacktitle=qianfan_blue!85!black,
  fonttitle=\small\bfseries
]
\label{box:worked-example}
\footnotesize
\textbf{1. Desensitized User Query $q$ ($32$ words):}\\
\emph{``Our department is the Learning and Development department. Help me create a webpage to introduce our department, with the goal of letting the audience understand that we can provide training services.''}

\vspace{4pt}
\textbf{2. Structured PRD $p$ (Abridged from $7$ sections, $6{,}288$ chars):}
\begin{itemize}[leftmargin=1.3em, itemsep=1.5pt, topsep=2pt]
    \item \textbf{\S1--\S2 Overview \& Target Roles:} Internal enterprise L\&D portal serving (i) employees browsing available training, (ii) department heads submitting custom training inquiries, and (iii) leadership reviewing training impact metrics.
    \item \textbf{\S3 Page Tree \& Module Specs ($6$ routes):}
    \texttt{Home} (mission, vision, core value proposition, top navigation) $\cdot$
    \texttt{Training Services} (card grid covering $\ge 4$ categories: leadership, onboarding, professional skills, team building) $\cdot$
    \texttt{About Us} (scope, capabilities, training methodology, faculty profiles) $\cdot$
    \texttt{Data \& Results} (quantitative KPIs: coverage headcount, course count, satisfaction rate) $\cdot$
    \texttt{Learner Testimonials} ($\ge 3$ attribution cards with learner/department, course, feedback, rating) $\cdot$
    \texttt{Contact \& Inquiry} (required-field consultation form + direct contact block).
    \item \textbf{\S4--\S5 Business Rules \& Boundary Handling:} Submit button blocked or validation prompt triggered when required inquiry fields (\emph{name, department, contact info, training needs}) are incomplete; valid submissions persist to the SQLite backend; top navigation highlights the active route; empty states render explicit fallback copy rather than blank containers.
    \item \textbf{\S6--\S7 Action-Level Acceptance Criteria \& Out-of-Scope Boundary:} Six end-to-end user verification actions across all six routes; explicitly excludes user login/auth, course scheduling calendars, search, multilingual switching, and admin back-office views so builders and judges share an unambiguous scope boundary.
\end{itemize}

\vspace{3pt}
\textbf{3. Interactive Usability Judging Protocol ($R_u$):}\\
Operating a live Chromium session against the restored Next.js + SQLite container, the usability judge executes all six acceptance workflows (including submitting incomplete vs.\ valid consultation forms and verifying SQLite persistence) and emits structured Markdown pass/fail tables over \emph{core} and \emph{non-core} checkpoints:
\begin{itemize}[leftmargin=1.3em, itemsep=1pt, topsep=2pt]
    \item \textbf{Unusable:} Any core route/workflow blocked, missing/broken SQLite persistence despite \texttt{has\_db=true}, severe blank/error screen, language mismatch, or $>5$ broken non-core features.
    \item \textbf{Basically Usable:} All core workflows and database writes succeed with normal rendering and $\le 5$ non-core issues.
    \item \textbf{Excellent:} All core workflows and database state mutations succeed accurately, repeated navigation/interactions remain error-free without state corruption, and non-core issues are $\le 3$ with no user workaround required.
\end{itemize}
\end{tcolorbox}

\textbf{Aesthetics 47-Item Checklist and Positive \texttt{visual\_strengths} Specification.}
The versioned aesthetics rubric $R_a$ evaluates $47$ binary items across nine dimensions over desktop (\texttt{1280x800}) and mobile (\texttt{390x844}) multi-state screenshots: eight negative defect-avoidance dimensions ($36$ items total, where \texttt{exist=0} earns one good vote) and one positive highlight-presence dimension, \texttt{visual\_strengths} ($11$ items, where \texttt{exist=1} earns one good vote). Under the deterministic \texttt{robust\_precision} policy, an evaluable application passes the binary aesthetic gate if and only if it clears both the two-stage/consensus vote gate and the conjunctive dimension gate: \texttt{layout\_hierarchy}${}\ge 3/4$, \texttt{craftsmanship\_finish}${}\ge 4/5$, \texttt{cross\_page\_consistency}${}=3/3$, \texttt{visual\_strengths}${}\ge 4/11$, and at least one perfection anchor (\texttt{layout\_hierarchy}${}=4/4$, \texttt{craftsmanship\_finish}${}=5/5$, or \texttt{global\_aesthetic\_quality}${}=2/2$). Table~\ref{tab:visual-strengths} lists all $11$ positive \texttt{visual\_strengths} items that drive $55.6\%$ of cross-model aesthetic discrimination (Section~\ref{sec:analysis:aesthetics}).

\begin{table}[H]
\centering
\footnotesize
\setlength{\tabcolsep}{5pt}
\renewcommand{\arraystretch}{1.14}
\begin{tabularx}{\textwidth}{@{}l>{\raggedright\arraybackslash}X@{}}
\toprule
\textbf{Checklist Key (\texttt{visual\_strengths})} & \textbf{Operational Positive Trigger (\texttt{exist=1}) and Disqualifiers} \\
\midrule
\texttt{pos\_has\_high\_quality\_visual} & First screen features a curated focal visual (bespoke illustration, custom 3D/media, art-directed photography, or high-craft typographic composition); generic stock photos, raw AI filler, plain text/icon/card grids, or inner-page quality drops score \texttt{0}. \\
\texttt{pos\_typography\_has\_craft} & Renders deliberate, recognizable typefaces establishing stable headline, body, and numeric rhythm across hero and key sections; system defaults or basic size/weight scaling score \texttt{0}. \\
\texttt{pos\_color\_palette\_deliberate} & Assigns explainable roles to primary, secondary, neutral, and accent colors reinforcing domain mood, hierarchy, and state; merely clean grayscale or generic SaaS gradients score \texttt{0}. \\
\texttt{pos\_distinctive\_brand\_aesthetic} & Establishes a memorable, non-interchangeable visual signature (motif, typographic voice, palette, or motion) distinct from generic templates; polish without articulable uniqueness scores \texttt{0}. \\
\texttt{pos\_ownable\_brand\_system} & Palette, type, imagery, layout, and component language cohere around one concrete product concept identifiable even with the logo masked; uniform accent colors or stock UI kits score \texttt{0}. \\
\texttt{pos\_visual\_concept\_serves\_content} & Visual motifs, graphics, or interactive motion directly explain, navigate, demonstrate, or structure domain content to reduce comprehension cost; purely decorative flair scores \texttt{0}. \\
\texttt{pos\_premium\_visual\_finish} & Hero and core views achieve commercial/award-grade coordination across whitespace ratios, micro-detailing, component texture, text--media balance, and responsive presentation. \\
\texttt{pos\_coherent\_art\_direction} & Multiple pages, viewports, or interactive states follow one extensible creative direction serving the same theme, beyond mere component reuse, shared navbars, or matching card borders. \\
\texttt{pos\_complete\_brand\_visual\_system} & With title masked, hero and key views exhibit $\ge 3$ independent product-specific design cues (color, type, graphics, components), at least one organizing domain content into a graphic relation. \\
\texttt{pos\_content\_backed\_visual\_concept} & Visual claims are grounded in inspectable product details, working interactive demos, cases, or concrete domain data; abstract slogans or explicitly labeled dummy/sample data score \texttt{0}. \\
\texttt{pos\_award\_grade\_execution\_across\_views} & Desktop, mobile, landing page, and at least one key inner route/secondary state all sustain commercial/award-grade finish without mobile or sub-page degradation. \\
\bottomrule
\end{tabularx}
\caption{Complete specification of the $11$ positive checklist items in \texttt{visual\_strengths} from the \bench{} aesthetic judge policy (\texttt{robust\_precision} requires $\ge 4/11$ positive triggers alongside negative-dimension gates).}
\label{tab:visual-strengths}
\end{table}

\section{Harness Configuration and Per-Model Inference Settings}
\label{app:harness}
\label{app:infer}

All nine evaluated models are served through the unified OpenRouter OpenAI-compatible Chat Completions endpoint (\url{https://openrouter.ai/api/v1}) and share identical harness execution budgets: \texttt{MAX\_TOOL\_STEPS}${=}150$, up to four independent construction rollout attempts per case (evaluating the first valid sealed build), \texttt{stream=true}, \texttt{tool\_choice=auto}, \texttt{parallel\_tool\_calls=false}, and isolated fresh-container restores for both usability and aesthetics judging. Table~\ref{tab:infer} summarizes the official OpenRouter model identifiers and decoding configurations used in our evaluation runs.

\begin{table}[H]
\centering
\small
\renewcommand{\arraystretch}{1.12}
\begin{tabular*}{\textwidth}{@{\extracolsep{\fill}}llccc@{}}
\toprule
\textbf{Model} & \textbf{OpenRouter Model ID} & \textbf{Reasoning Effort} & \textbf{Temp.} & \textbf{Context} \\
\midrule
Qwen3.8-Max             & \texttt{qwen/qwen3.8-max-0902}            & xhigh & 0.95 & 1M \\
Kimi K3                 & \texttt{moonshotai/kimi-k3}               & xhigh & 0.95 & 1M \\
Claude Opus 4.8         & \texttt{anthropic/claude-opus-4.8}        & xhigh & 0.95 & 1M \\
HY4-Preview             & \texttt{tencent/hy4-preview}              & xhigh & 0.95 & 1M \\
Qwen3.8-Flash           & \texttt{qwen/qwen3.8-flash}               & xhigh & 0.95 & 1M \\
DeepSeek-V4-Pro-0813    & \texttt{deepseek/deepseek-v4-pro-0813}    & xhigh & 0.95 & 1M \\
GLM-5.3                 & \texttt{z-ai/glm-5.3}                     & xhigh & 0.95 & 1M \\
DeepSeek-V4-Flash-0731  & \texttt{deepseek/deepseek-v4-flash-0731}  & xhigh & 0.95 & 1M \\
Qwen3.8-27B             & \texttt{qwen/qwen3.8-27b}                 & xhigh & 0.95 & 1M \\
\bottomrule
\end{tabular*}
\caption{Per-model OpenRouter identifiers and inference configuration under the fixed Code Arena construction scaffold.}
\label{tab:infer}
\end{table}

\section{Human Assessment Protocol and Single-Endpoint Breakdowns}
\label{app:reliability}
\label{app:reward:aggregation}

This appendix documents the exact aggregation rules, single-endpoint breakdowns, and data-hygiene notes behind the $184$-application Kimi K3 human assessment in Section~\ref{sec:reward:reliability} and Table~\ref{tab:agreement}.

\textbf{Model-Blind Multi-Specialist Protocol.}
Human evaluation was performed by a dedicated panel of more than ten domain application-evaluation specialists trained on the production rubrics. To eliminate model-brand bias and process-artifact leakage, the annotation interface enforced strict user-facing isolation: raters saw only the task specification, the structured evaluation rubric, and the live deployed application rendered in the browser/viewport exactly as an end user experiences it, with no exposure to model names, generation trajectories, tool-call traces, or underlying source files. Each task was independently evaluated by multiple specialists, and per-task ratings were resolved by majority voting before computing human--machine agreement.

\textbf{Sample Accounting ($N=184$).}
All $184$ tasks in \bench{} are included without exception, superseding an earlier $183$-case internal snapshot by incorporating complete reconciled records for \texttt{miaoda\_122} (automatic usability verdict: \emph{basically usable}) and \texttt{miaoda\_271} (desktop aesthetics audit flag on item \texttt{01}). Every percentage in Table~\ref{tab:agreement} and Table~\ref{tab:single-end} is directly recomputable from integer application counts over denominator $184$.

\textbf{Usability Endpoint Merge and Single-Endpoint Agreement.}
Let $h_{\text{PC}}(i)$ and $h_{\text{Mob}}(i)$ take values in the ordered set (\emph{excellent} $>$ \emph{basically usable} $>$ \emph{unusable}) for application $i$ on desktop and mobile viewports. Under the strict worst-case merge rule,
\[
h_{\text{joint}}(i) = \min\bigl(h_{\text{PC}}(i),\, h_{\text{Mob}}(i)\bigr), \qquad
y^{\text{use}}_{\text{human}}(i) = \mathbf{1}\bigl[h_{\text{joint}}(i) \neq \text{unusable}\bigr].
\]
Comparing $y^{\text{use}}_{\text{human}}(i)$ against the original binary automatic label $y^{\text{use}}_{\text{auto}}(i)$ yields $162/184$ matches ($88.04\%$). Table~\ref{tab:single-end} reports single-endpoint human--machine binary usability agreement prior to cross-endpoint worst-case merging: desktop reaches $172/184$ ($93.48\%$) and mobile reaches $164/184$ ($89.13\%$). Summing across both endpoints gives $336/368$ ($91.30\%$) matched endpoint judgments; because the $368$ judgments are paired observations over $184$ applications rather than $368$ independent tasks, the application-level worst-case rate ($88.04\%$) is reported as our primary reliability figure.

\begin{table}[H]
\centering
\small
\setlength{\tabcolsep}{5pt}
\renewcommand{\arraystretch}{1.1}
\begin{tabular*}{\textwidth}{@{\extracolsep{\fill}}lccc@{}}
\toprule
\textbf{Usability Comparison Granularity (Kimi K3)} & \textbf{Matched / Total} & \textbf{Diff.} & \textbf{Agreement (\%)} \\
\midrule
Desktop (PC) single-endpoint binary agreement      & $172 / 184$ & $12$ & 93.48 \\
Mobile single-endpoint binary agreement            & $164 / 184$ & $20$ & 89.13 \\
Paired endpoint judgments pooled (non-independent) & $336 / 368$ & $32$ & 91.30 \\
\midrule
\textbf{App-level worst-case merge (Primary, Table~\ref{tab:agreement})} & $\mathbf{162 / 184}$ & $\mathbf{22}$ & \textbf{88.04} \\
\bottomrule
\end{tabular*}
\caption{Single-endpoint vs.\ application-level human--machine binary usability agreement across the $184$ Kimi K3 applications.}
\label{tab:single-end}
\end{table}

\textbf{Aesthetics Audit-and-Remapping Procedure.}
Let $\mathbf{c}_0(i) \in \{0,1\}^{47}$ denote the original joint checklist vector produced by the aesthetics judge for application $i$, together with its recorded viewport access state $v_0(i)$. Human auditors inspect active triggers ($c_{0,k}(i)=1$) separately on desktop and mobile views, yielding error-flag sets $E_{\text{PC}}(i)$ and $E_{\text{Mob}}(i)$ mapped via a fixed case-and-index lookup table ($49$ desktop item corrections and $35$ mobile item corrections logged in total across the suite; note that cross-endpoint item counts overlap at the application level). Two corrected checklist vectors are formed by zeroing the respective flagged entries while preserving all other entries:
\[
c_{\text{PC},k}(i) = \begin{cases} 0 & \text{if } k \in E_{\text{PC}}(i), \\ c_{0,k}(i) & \text{otherwise}, \end{cases}
\qquad
c_{\text{Mob},k}(i) = \begin{cases} 0 & \text{if } k \in E_{\text{Mob}}(i), \\ c_{0,k}(i) & \text{otherwise}. \end{cases}
\]
Each corrected vector is passed independently through the fixed deterministic policy $f_{\text{RP}}$ (implemented by \texttt{predictAesthetic} under \texttt{robust\_precision}) with access state $v_0(i)$, and the post-audit binary label retains the worse of the two outputs:
\[
y^{\text{aes}}_{\text{audit}}(i) = \min\Bigl(f_{\text{RP}}\bigl(\mathbf{c}_{\text{PC}}(i), v_0(i)\bigr),\; f_{\text{RP}}\bigl(\mathbf{c}_{\text{Mob}}(i), v_0(i)\bigr)\Bigr).
\]
Note that taking the minimum of two separately remapped checklists is not algebraically equivalent to applying $f_{\text{RP}}$ once to the union or intersection of $E_{\text{PC}}$ and $E_{\text{Mob}}$, although intersection and worst-case output coincide numerically on this batch. Comparing $y^{\text{aes}}_{\text{audit}}(i)$ with the original automatic verdict $y^{\text{aes}}_{\text{auto}}(i) = f_{\text{RP}}(\mathbf{c}_0(i), v_0(i))$ yields $69$ positive/positive matches, $113$ negative/negative matches, $0$ positive-to-negative flips, and $2$ negative-to-positive flips, totaling $182 / 184$ unchanged binary verdicts ($98.91\%$).

\end{document}